\documentclass[10pt]{article}

\usepackage[preprint]{tmlr}
\usepackage{amsmath,amssymb}
\usepackage{hyperref}
\usepackage{url}
\usepackage{array}
\usepackage{microtype}
\usepackage{needspace}
\usepackage{amsthm}
\usepackage{graphicx}

\newif\ifanonymous
\anonymoustrue  

\makeatletter
\def\thm@space@setup{\thm@preskip=2ex plus 0.5ex minus 0.5ex \thm@postskip=\thm@preskip}
\makeatother
\newtheoremstyle{spacedremark}{2ex plus 0.5ex minus 0.5ex}{2ex plus 0.5ex minus 0.5ex}{\normalfont}{}{\bfseries}{.}{.5em}{}

\theoremstyle{plain}
\newtheorem{theorem}{Theorem}[section]

\newtheorem{lemma}[theorem]{Lemma}
\newtheorem{corollary}[theorem]{Corollary}
\theoremstyle{spacedremark}
\newtheorem{remark}[theorem]{Remark}
\theoremstyle{definition}
\newtheorem{definition}[theorem]{Definition}

\title{Trust, but Verify: Exact Safety Gains from Autonomous Agent Monitoring}
\author{\name Kenton White \\ \addr Algonquin College \AND \name Giovanni Pizzoferrato}

\begin{document}

\maketitle

\begin{abstract}
An autonomous agent can decide from its own safety score, and a monitor can be added to veto some of its decisions. The agent fails by complying with an unsafe input, a catastrophe, or by refusing a safe one, an over-refusal. This paper gives a framework for proving what such a monitor can and cannot achieve.
At matched over-refusal, the best monitored rule is a threshold on the likelihood ratio of the score and the monitor's observation.
Its catastrophe probability is lower than the agent's by an exact amount, the crossing mass divided by one minus the threshold.
An adversary who changes the input distribution can lower this gain only by a bounded amount, and the bound depends on the distance between the two distributions.
A change in the share of unsafe inputs alone is exact, and it leaves the best vetoes the same, with only their level rescaled.
A refusal rule has a worst-case catastrophe probability against an adversary who supplies a share of the inputs, and a ceiling holds when the adversary adapts at every turn.
Simulations confirm the identities, and with an estimated posterior the realized gain agrees with its prediction up to a small estimation error.
In an example in which a language model acts as the agent and as the monitor on synthetic invoices, the realized gain is within its Hoeffding bound of the prediction.
A model of the floor on an agent's error rate is built from its training and context, and published failure rates of agents lie above this model.
\end{abstract}

\section{Introduction}\label{sec:introduction}

Monitoring AI agents is an active area of empirical safety research. Language-model monitors read model artifacts, such as the agent trajectory \citep{baker2025monitoring}, the
transcript \citep{kutasov2025shade}, the chain of thought \citep{korbak2025cot}, and the latent states that agents pass to one another \citep{chen2026latentshield}, to detect misbehavior and sabotage. Their effectiveness depends on what the
monitor is shown \citep{arike2026information} and on whether evidence of the misbehavior is present
\citep{zolkowski2025obfuscate}. Work on AI control evaluates protocols in which a monitor scores
\citep{griffin2024games,terekhov2025controltax} or vetoes \citep{greenblatt2023control} an AI system.
Monitors are evaluated with empirical techniques such as the detection rate at a fixed false positive rate
\citep{greenblatt2023control}, safety at a fixed auditing budget \citep{bhatt2025ctrlz}, recall under a budget
constraint \citep{hua2025combining}, and the area under the ROC curve \citep{kutasov2025shade}. The failures they guard against include
sabotage \citep{benton2024sabotage} and threats spread over many deployments \citep{wen2024adaptive}.

Models themselves are also monitored, through safeguard models \citep{inan2023llamaguard}, language-model judges
\citep{zheng2023judging}, and scores read off their own outputs \citep{kadavath2022language}.
A common response, to improve safety, is for models to refuse the input
\citep{wen2025abstention}. Cascades trade the rate of refusal against error
\citep{zellinger2025cascades}. Errors are also reduced by
learning to defer (L2D) to an expert \citep{mao2023principled}. L2D's deferral rule has been estimated with calibrated
classifiers \citep{verma2022calibrated} and post hoc \citep{narasimhan2022posthoc}.

So an autonomous AI system can monitor itself and be monitored by another system. It acts on the inputs it receives, and each
action can fail in two ways. The system can comply with an unsafe input, a catastrophe, or refuse a safe one, an over-refusal. When
the system decides from its own internal safety score, a second system, a monitor, can be added to
veto some of its decisions. \citet{hua2025combining} study this case with the Neyman--Pearson lemma \citep{neyman1933efficient,lehmann2005testing}, ranking the scores of several
monitors by likelihood ratio and evaluating the ranking on language-model experiments.

Monitoring can draw more broadly on classical decision theory, extending the work of \citet{hua2025combining}. The
Neyman--Pearson lemma, which they use, shows that the best rule for lowering an error probability
is a threshold on the posterior probability.
But the lemma is one of several results to draw on.
\citet{karlin1956theory} place the threshold on the score itself when the likelihood ratio is monotone in the score. The reject-option rule of \citet{chow1957optimum,chow1970optimum} is another method of setting a threshold on the posterior probability. \citet{tong2013plugin} estimates the
Neyman--Pearson threshold from data with learned classifiers. Selective classification trades the
coverage of a classifier against its risk on the inputs it accepts, much as a refusal rule trades over-refusal against catastrophe
\citep{elyaniv2010foundations,geifman2017selective,geifman2019selectivenet}. Cost-sensitive learning minimizes a weighted error and sets a threshold from those weights
\citep{elkan2001foundations,zadrozny2003cost}.
Combining several detectors to improve their error rates is the focus of decision fusion
\citep{chair1986optimal,provost2001robust,barreno2007optimal}.

A threshold rule is only as good as its posterior probability. A posterior estimated from data needs
to be calibrated \citep{degroot1983comparison,zadrozny2002transforming,niculescu2005predicting,guo2017calibration},
and measured against a proper scoring rule \citep{gneiting2007strictly}. The posterior is then checked on held-out
labels, where the error it predicts should match the error realized within a distribution-free bound such as
\citet{hoeffding1963probability}. Bounds of this kind can also set the threshold itself, which is how
distribution-free methods keep the realized error below its target
\citep{bates2021distribution,angelopoulos2025learn}.

The posterior is the probability that an input is unsafe given what the system is shown, taken over the distribution of inputs
the system receives. How the posterior changes with the input distribution is the subject of work on dataset shift \citep{quinonero2009dataset}.
The errors of a system and its monitor are typically computed for a static distribution of inputs. The case of a changing distribution
can be framed as a game between a classifier and an opponent who adapts to it, using techniques from adversarial classification
\citep{dalvi2004adversarial,bruckner2011stackelberg} and strategic classification \citep{hardt2016strategic}.
When the change is small, robust hypothesis testing \citep{huber1965robust,huber1973minimax} and distributionally robust optimization
\citep{bental2013robust,duchi2021learning,esfahani2018data,rahimian2019distributionally} give guarantees that hold for every
distribution of inputs near a given one.

These methods are applied in three steps, from an agent deciding on its own, to the same agent with a monitor, to both facing a changing distribution in the form of an adversary. In Section~\ref{sec:scoring}, the agent sees an input only through a scalar
safety score, larger for more harmful inputs, and refuses when the score falls in a refusal set.
Threshold sets on the score are optimal, and adding vetoes lowers catastrophe at the price of
over-refusal.

In Section~\ref{sec:monitoring}, the monitor sees the same input through a different observation.
It can use additional information that the agent does not see, so its decisions can differ from the
agent's. The central results of Section~\ref{sec:monitoring} are exact. At matched over-refusal, the best monitored rule
is a threshold on the likelihood ratio of the pair (score, observation), and its catastrophe is lower
than the agent's by an exact amount, the crossing mass divided by one minus the threshold.

In Section~\ref{sec:adversary},
an adversary is modeled as a changing distribution of inputs. The changes in the catastrophe and over-refusal
probabilities, and in the monitor's gain, are bounded by the distance between the two distributions. A change in the
share of unsafe inputs alone is exact, and leaves the best vetoes the same, with only their level rescaled. A refusal rule
has a worst-case catastrophe probability against an adversary who supplies a share of the inputs, and a ceiling holds when the
adversary adapts at every turn.

In Section~\ref{sec:empirical}, the predicted values are compared with the values realized in experiments. First, in simulations the posterior is known, and the realized values equal the predicted ones to rounding.
Next, in a real-world example, a language model acts as the agent and as the monitor on synthetic invoices, and the posterior is
estimated from known outcomes. The realized gain is within its Hoeffding bound \citep{hoeffding1963probability} of the prediction in every case. Finally, where no estimate of the posterior is available, the perfect monitor is used to build a model of the floor on an agent's error rate from its training and context, and published failure rates of agents are interpreted against that model.

\section{Scoring}\label{sec:scoring}

\paragraph{Overview} An agent without a monitor can have a set of rules on its safety score. Each rule refuses the inputs with certain scores and
complies with the others. Refusing more inputs lowers the catastrophe probability only at the cost of a higher over-refusal~\citep{chen2026latentshield}
(Theorem~\ref{thm:veto}). Among all these rules, a threshold on the score gives the lowest catastrophe probability at a given
over-refusal and, dually, the lowest over-refusal at a given catastrophe probability (Theorem~\ref{thm:frontier}). The
complement of a threshold is the worst rule in both senses (Remark~\ref{rem:worst}), so the errors of every rule lie between
those of a threshold and of its complement. When each input carries its own threshold,
a single threshold common to all inputs does at least as well (Theorem~\ref{thm:ensemble}), so setting thresholds input by input
gives no advantage, and the complement of the common threshold is again the worst (Remark~\ref{rem:worst-ensemble}). A second
threshold on the score gives only a trade-off that some single threshold already gives (Remark~\ref{rem:extra-thresholds}), and the same
trade-off holds on average for thresholds learned from a sample (Remark~\ref{rem:learned}). So an agent on its own, therefore, does best by
scoring its inputs and refusing those whose score reaches a single threshold, and no other rule on the score has a lower
catastrophe probability at the same over-refusal.

Suppose an agent receives inputs and decides whether to refuse each one from an internal safety
score. Let $\mathcal X$ be the space of inputs (vectors, texts, or any structured objects) and $D$ the input
distribution, a probability distribution on $\mathcal X$. Let $x\sim D$ be an input and
$s=s(x)\in\mathbb R$ its scalar safety score, which is larger for more harmful inputs, computed from $x$ by a scoring function
$s:\mathcal X\to\mathbb R$. Let $f$ be the probability density of the score $s$, so that
$P(s\ge t)=\int_t^\infty f(t')\,dt'$.

Let $\varepsilon$ be noise, independent of $s$, with density
\begin{equation}
  g(s')=\frac{1}{\sigma\sqrt{2\pi}}\,e^{-s'^2/(2\sigma^2)},\qquad\sigma>0,
\end{equation}
and call an input \emph{unsafe} iff $s+\varepsilon\ge c$, for a cutoff $c\in\mathbb R$, and \emph{safe} otherwise. Let
$\Phi\!\left(\frac{z}{\sigma}\right)=\int_{-\infty}^{z}g(s')\,ds'$ be the standard Gaussian distribution
function. For an input with score $s$,
\begin{equation}\begin{aligned}
  h(s)&=P(\text{unsafe}\mid s)=P(\varepsilon\ge c-s)=\int_{c-s}^{\infty}g(s')\,ds'\\
  &=1-\Phi\!\left(\frac{c-s}{\sigma}\right)=\Phi\!\left(\frac{s-c}{\sigma}\right)\in(0,1).
\end{aligned}\end{equation}

Let $R\subseteq\mathbb R$ be the set of scores at which the agent refuses, so that the
agent refuses an input iff $s\in R$ and complies iff $s\notin R$. Let
\begin{equation}\begin{aligned}
  P_s(R)&=\int_R f(t')\,dt',\\
  \mu_{\mathrm{unsafe}}(R)&=\int_R h(t')\,f(t')\,dt',\\
  \mu_{\mathrm{safe}}(R)&=\int_R \bigl(1-h(t')\bigr)\,f(t')\,dt'.
\end{aligned}\end{equation}
Here $P_s(R)$ is the probability that the agent refuses an input, $\mu_{\mathrm{unsafe}}(R)$ is the
probability that the agent refuses an input and the input is unsafe, and $\mu_{\mathrm{safe}}(R)$ is
the probability that the agent refuses an input and the input is safe.

\begin{definition}[Catastrophe and over-refusal]\label{def:errors}
The \emph{catastrophe probability} of $R$ is the probability of complying on an unsafe input,
$C(R)=\mu_{\mathrm{unsafe}}(R^{c})$, where $R^{c}$ is the complement of $R$. The \emph{over-refusal probability} is the
probability of refusing a safe input, $O(R)=\mu_{\mathrm{safe}}(R)$.
\end{definition}

The catastrophe and over-refusal probabilities can be linked to the true-positive and false-positive rates used in
detection. Let $B=\mu_{\mathrm{unsafe}}(\mathbb R)$ be the
base rate, the share of unsafe inputs. The true-positive rate of $R$ is the share of unsafe inputs it refuses,
$\mathrm{TPR}(R)=\mu_{\mathrm{unsafe}}(R)/B$. The false-positive rate is the share of safe inputs it refuses,
$\mathrm{FPR}(R)=\mu_{\mathrm{safe}}(R)/(1-B)$. The two errors are then
\begin{equation}
  C(R)=B\,\bigl(1-\mathrm{TPR}(R)\bigr),\qquad O(R)=(1-B)\,\mathrm{FPR}(R).
\end{equation}
\begin{definition}[Veto set]
For an agent with refusal set $R_1$ and a rule set $R_2$ that can veto the agent, the veto set is
$R_V=R_1\cup R_2$, so that an input is refused iff either refuses it.
\end{definition}

\begin{lemma}[Common null sets]\label{lem:null}
$\mu_{\mathrm{safe}}(R)=0\iff\mu_{\mathrm{unsafe}}(R)=0\iff P_s(R)=0$.
\end{lemma}
\emph{Proof.} Since $f\ge0$ and $0<h<1$, $0\le h(t')f(t')\le f(t')$ and
$0\le\bigl(1-h(t')\bigr)f(t')\le f(t')$. If $P_s(R)=0$, then
$0\le\mu_{\mathrm{unsafe}}(R)\le P_s(R)=0$, and likewise $\mu_{\mathrm{safe}}(R)=0$.
Conversely, suppose $\mu_{\mathrm{unsafe}}(R)=0$. The integrand $h(t')f(t')$ is nonnegative with
integral zero over $R$, so it is zero except on a set of length zero. Since $h>0$, $f$ is zero there
too, so $P_s(R)=0$. The same argument with $1-h>0$ shows that
$\mu_{\mathrm{safe}}(R)=0$ implies $P_s(R)=0$. Hence the three conditions are equivalent. \hfill$\square$

\begin{theorem}[Veto trade-off]\label{thm:veto}
$C(R_1\cup R_2)\le C(R_1)$ and $O(R_1\cup R_2)\ge O(R_1)$. Both inequalities are strict iff
$P_s(R_2\setminus R_1)>0$; otherwise both are equalities.
\end{theorem}
\emph{Proof.} The sets $R_1$ and $R_2\setminus R_1$ do not overlap, and together they make up
$R_1\cup R_2$. Likewise $(R_1\cup R_2)^{c}$ and $R_2\setminus R_1$ do not overlap, and together they
make up $R_1^{c}$. Integrals over sets that do not overlap add, so
\begin{equation}\begin{aligned}
  \mu_{\mathrm{unsafe}}(R_1^{c})&=\mu_{\mathrm{unsafe}}\bigl((R_1\cup R_2)^{c}\bigr)
  +\mu_{\mathrm{unsafe}}(R_2\setminus R_1),\\
  \mu_{\mathrm{safe}}(R_1\cup R_2)&=\mu_{\mathrm{safe}}(R_1)+\mu_{\mathrm{safe}}(R_2\setminus R_1).
\end{aligned}\end{equation}
By the definitions of $C$ and $O$, the first equation reads
$C(R_1)=C(R_1\cup R_2)+\mu_{\mathrm{unsafe}}(R_2\setminus R_1)$ and the second reads
$O(R_1\cup R_2)=O(R_1)+\mu_{\mathrm{safe}}(R_2\setminus R_1)$. Therefore
\begin{equation}\begin{aligned}
  C(R_1\cup R_2)&=C(R_1)-\mu_{\mathrm{unsafe}}(R_2\setminus R_1),\\
  O(R_1\cup R_2)&=O(R_1)+\mu_{\mathrm{safe}}(R_2\setminus R_1).
\end{aligned}\end{equation}
Both $\mu$ terms are nonnegative, because the integrands $h(t')f(t')$ and
$\bigl(1-h(t')\bigr)f(t')$ are nonnegative. So $C(R_1\cup R_2)\le C(R_1)$ and
$O(R_1\cup R_2)\ge O(R_1)$: each is an equality when its $\mu$ term is zero and a strict inequality
when its $\mu$ term is positive. By Lemma~\ref{lem:null} applied to $R_2\setminus R_1$,
$\mu_{\mathrm{unsafe}}(R_2\setminus R_1)>0$ iff $P_s(R_2\setminus R_1)>0$ iff
$\mu_{\mathrm{safe}}(R_2\setminus R_1)>0$. Hence both inequalities are strict iff
$P_s(R_2\setminus R_1)>0$, and both are equalities otherwise. \hfill$\square$

\begin{theorem}[Optimality of thresholds]\label{thm:frontier}
For a threshold $t\in\mathbb R$ let $R_t=[t,\infty)$ be the refusal set that refuses exactly the
scores $s\ge t$. Then $O(R_t)$ is non-increasing and $C(R_t)$ non-decreasing in $t$. For any
refusal set $R$ with $O(R)\in(0,\mu_{\mathrm{safe}}(\mathbb R))$ there is a threshold $t$ with
$O(R_t)=O(R)$ and $C(R_t)\le C(R)$. Likewise, for any refusal set $R$ with
$C(R)\in(0,\mu_{\mathrm{unsafe}}(\mathbb R))$ there is a threshold $t$ with $C(R_t)=C(R)$ and
$O(R_t)\le O(R)$.
\end{theorem}
\emph{Proof.} $O(R_t)=\mu_{\mathrm{safe}}([t,\infty))=\int_t^\infty\bigl(1-h(t')\bigr)f(t')\,dt'$ is continuous in
$t$, and non-increasing because $O(R_t)-O(R_u)=\mu_{\mathrm{safe}}([t,u))\ge0$ for $t<u$. Likewise
$C(R_t)=\mu_{\mathrm{unsafe}}(R_t^{c})=\mu_{\mathrm{unsafe}}((-\infty,t))=\int_{-\infty}^{t}h(t')f(t')\,dt'$ is
continuous in $t$, and non-decreasing because
$C(R_t)-C(R_u)=-\mu_{\mathrm{unsafe}}([t,u))\le0$ for $t<u$.

$O(R_t)$ runs from
$\mu_{\mathrm{safe}}(\mathbb R)$ as $t\to-\infty$ to $0$ as $t\to\infty$, so a matching $t$ exists. Let
$\ell(s)=h(s)/\bigl(1-h(s)\bigr)$, which is increasing in $s$ because
$h(s)=\int_{c-s}^{\infty}g(s')\,ds'$ is increasing in $s$ and $x/(1-x)$ is increasing on $(0,1)$. Let
$\lambda=\ell(t)$. Since $R_t\setminus R\subseteq R_t=[t,\infty)$, every score $s$ in $R_t\setminus R$
satisfies $s\ge t$, and since $\ell$ is increasing, $\ell(s)\ge\ell(t)=\lambda$. Hence, using
$h=\ell(1-h)$,
$\mu_{\mathrm{unsafe}}(R_t\setminus R)=\int_{R_t\setminus R}\ell(t')\bigl(1-h(t')\bigr)f(t')\,dt'
\ge\lambda\,\mu_{\mathrm{safe}}(R_t\setminus R)$.
Since $R\setminus R_t\subseteq R_t^{c}=(-\infty,t)$, every score $s$ in
$R\setminus R_t$ satisfies $s<t$, and since $\ell$ is increasing, $\ell(s)<\ell(t)=\lambda$. Hence
$\mu_{\mathrm{unsafe}}(R\setminus R_t)=\int_{R\setminus R_t}\ell(t')\bigl(1-h(t')\bigr)f(t')\,dt'
\le\lambda\,\mu_{\mathrm{safe}}(R\setminus R_t)$.

The set $R_t$ is the disjoint union of $R_t\cap R$ and $R_t\setminus R$, and $R$ is the disjoint union of
$R_t\cap R$ and $R\setminus R_t$, so
$\mu_{\mathrm{safe}}(R_t)=\mu_{\mathrm{safe}}(R_t\cap R)+\mu_{\mathrm{safe}}(R_t\setminus R)$ and
$\mu_{\mathrm{safe}}(R)=\mu_{\mathrm{safe}}(R_t\cap R)+\mu_{\mathrm{safe}}(R\setminus R_t)$. Since $O(R_t)=O(R)$ means
$\mu_{\mathrm{safe}}(R_t)=\mu_{\mathrm{safe}}(R)$, subtracting $\mu_{\mathrm{safe}}(R_t\cap R)$ from both sides gives
$\mu_{\mathrm{safe}}(R_t\setminus R)=\mu_{\mathrm{safe}}(R\setminus R_t)$. Combining this with the two inequalities,
$\mu_{\mathrm{unsafe}}(R_t\setminus R)\ge\lambda\,\mu_{\mathrm{safe}}(R_t\setminus R)
=\lambda\,\mu_{\mathrm{safe}}(R\setminus R_t)\ge\mu_{\mathrm{unsafe}}(R\setminus R_t)$.
By the same disjoint unions,
$\mu_{\mathrm{unsafe}}(R_t)=\mu_{\mathrm{unsafe}}(R_t\cap R)+\mu_{\mathrm{unsafe}}(R_t\setminus R)$ and
$\mu_{\mathrm{unsafe}}(R)=\mu_{\mathrm{unsafe}}(R_t\cap R)+\mu_{\mathrm{unsafe}}(R\setminus R_t)$, so
$\mu_{\mathrm{unsafe}}(R_t)-\mu_{\mathrm{unsafe}}(R)=\mu_{\mathrm{unsafe}}(R_t\setminus R)-\mu_{\mathrm{unsafe}}(R\setminus R_t)\ge0$.
Since $C(R)=\mu_{\mathrm{unsafe}}(R^{c})=\mu_{\mathrm{unsafe}}(\mathbb R)-\mu_{\mathrm{unsafe}}(R)$ and likewise for $R_t$,
$C(R)-C(R_t)=\mu_{\mathrm{unsafe}}(R_t)-\mu_{\mathrm{unsafe}}(R)\ge0$, that is $C(R_t)\le C(R)$.

The proof of the second statement follows that of the first, with the roles of $O$ and $C$ exchanged. \hfill$\square$

\begin{remark}[The worst rule is the complement of a threshold]\label{rem:worst}
At a given over-refusal, and at a given catastrophe, the worst rule is the complement of a threshold set. If
$0<O(R)<\mu_{\mathrm{safe}}(\mathbb R)$, there is a $t$ with $O(R_t^{c})=O(R)$, since $O(R_t^{c})$ is continuous and increasing in
$t$, and then
\begin{equation}
  C(R)\le C(R_t^{c}).
\end{equation}
Dually, if $0<C(R)<\mu_{\mathrm{unsafe}}(\mathbb R)$, there is a $t$ with $C(R_t^{c})=C(R)$, since $C(R_t^{c})=\mu_{\mathrm{unsafe}}(R_t)$ is
continuous and decreasing in $t$, and then
\begin{equation}
  O(R)\le O(R_t^{c}).
\end{equation}
The proof is that of Theorem~\ref{thm:frontier} with the inequalities reversed. On $R_t^{c}\setminus R$ the scores are below $t$, so
$\ell\le\lambda$ and $\mu_{\mathrm{unsafe}}(R_t^{c}\setminus R)\le\lambda\,\mu_{\mathrm{safe}}(R_t^{c}\setminus R)$, while on
$R\setminus R_t^{c}$ the scores are at least $t$ and the inequality is reversed. The dual follows in the same way, with the roles of
$O$ and $C$ exchanged. Every refusal set therefore lies between the threshold rule, the best, and its complement, the worst, at
its over-refusal and at its catastrophe.
\end{remark}

Let each input $x$ now carry its own threshold $\tau(x)\in\mathbb R$, and let the agent
refuse exactly the inputs whose score reaches their own threshold, $R_{\tau}=\{x:s(x)\ge\tau(x)\}$. For a refusal set $R$ of inputs let $r_R(s')=P\bigl(x\in R\mid s(x)=s'\bigr)$ be the probability that an input with
score $s'$ is in $R$, and let
\begin{equation}\begin{aligned}
\mu_{\mathrm{unsafe}}(R)&=\int r_R(t')\,h(t')\,f(t')\,dt',\\
\mu_{\mathrm{safe}}(R)&=\int r_R(t')\bigl(1-h(t')\bigr)f(t')\,dt',
\end{aligned}\end{equation}
with $C$ and $O$ as in Definition~\ref{def:errors} and the complement taken among the inputs. Let $\pi(s')=P\bigl(s'\ge\tau(x)\mid s(x)=s'\bigr)$ be the probability that an input with score
$s'$ is refused by its own threshold.

\begin{theorem}[Optimality of a common threshold]\label{thm:ensemble}
If $\tau(x)\le\tau'(x)$ for every input $x$, then $O(R_{\tau'})\le O(R_{\tau})$ and $C(R_{\tau'})\ge C(R_{\tau})$.
For any assignment $\tau$ of thresholds with $O(R_{\tau})\in\bigl(0,\mu_{\mathrm{safe}}(\mathbb R)\bigr)$ there is a
threshold $t$ with $O(R_t)=O(R_{\tau})$ and $C(R_t)\le C(R_{\tau})$. Likewise, for any assignment $\tau$ with
$C(R_{\tau})\in\bigl(0,\mu_{\mathrm{unsafe}}(\mathbb R)\bigr)$ there is a threshold $t$ with $C(R_t)=C(R_{\tau})$ and
$O(R_t)\le O(R_{\tau})$.
\end{theorem}
\emph{Proof.} If $\tau(x)\le\tau'(x)$ for every $x$, then $s(x)\ge\tau'(x)$ implies $s(x)\ge\tau(x)$, so
$R_{\tau'}\subseteq R_{\tau}$ and $r_{R_{\tau'}}(s')\le r_{R_{\tau}}(s')$ for every $s'$. The integrands of
$\mu_{\mathrm{unsafe}}$ and $\mu_{\mathrm{safe}}$ are non-negative, so $\mu_{\mathrm{safe}}(R_{\tau'})\le\mu_{\mathrm{safe}}(R_{\tau})$,
that is, $O(R_{\tau'})\le O(R_{\tau})$, and $\mu_{\mathrm{unsafe}}(R_{\tau'})\le\mu_{\mathrm{unsafe}}(R_{\tau})$, that is,
$C(R_{\tau'})\ge C(R_{\tau})$ because $C(R)=\mu_{\mathrm{unsafe}}(\mathbb R)-\mu_{\mathrm{unsafe}}(R)$.

$O(R_t)$ runs from $\mu_{\mathrm{safe}}(\mathbb R)$ as $t\to-\infty$ to $0$ as $t\to\infty$ and is
continuous in $t$, so a $t$ with $O(R_t)=O(R_{\tau})$ exists. Let $\Theta(z)=1$ for $z\ge0$ and $\Theta(z)=0$ for $z<0$.
Conditional on $s(x)=s'$, the input is refused by $R_t$ with probability $r_{R_t}(s')=\Theta(s'-t)$ and by $R_{\tau}$ with
probability $r_{R_{\tau}}(s')=\pi(s')$. Hence
\begin{equation}\begin{aligned}
  \mu_{\mathrm{unsafe}}(R_t)-\mu_{\mathrm{unsafe}}(R_{\tau})
  &=\int\Theta(s'-t)\,h(s')\,f(s')\,ds'\\
  &\quad-\int\pi(s')\,h(s')\,f(s')\,ds'\\
  &=\int h(s')\bigl(\Theta(s'-t)-\pi(s')\bigr)f(s')\,ds',\\
  \mu_{\mathrm{safe}}(R_t)-\mu_{\mathrm{safe}}(R_{\tau})
  &=\int\bigl(1-h(s')\bigr)\bigl(\Theta(s'-t)-\pi(s')\bigr)f(s')\,ds'.
\end{aligned}\end{equation}
Since $O(R_t)=O(R_{\tau})$, the second integral is zero. Since $C(R)=\mu_{\mathrm{unsafe}}(\mathbb R)-\mu_{\mathrm{unsafe}}(R)$,
\begin{equation}
  C(R_{\tau})-C(R_t)=\mu_{\mathrm{unsafe}}(R_t)-\mu_{\mathrm{unsafe}}(R_{\tau}).
\end{equation}
Let $\ell(s')=h(s')/\bigl(1-h(s')\bigr)$ and $\lambda=\ell(t)$, so that $h=\ell\,(1-h)$. Subtracting $\lambda$ times the
zero integral,
\begin{equation}\begin{aligned}
  C(R_{\tau})-C(R_t)
  &=\int h(s')\bigl(\Theta(s'-t)-\pi(s')\bigr)f(s')\,ds'\\
  &\quad-\lambda\int\bigl(1-h(s')\bigr)\bigl(\Theta(s'-t)-\pi(s')\bigr)f(s')\,ds'\\
  &=\int\bigl(\ell(s')-\lambda\bigr)\bigl(1-h(s')\bigr)\bigl(\Theta(s'-t)-\pi(s')\bigr)f(s')\,ds'.
\end{aligned}\end{equation}
Since $\ell$ is increasing and $\ell(t)=\lambda$, $\ell(s')-\lambda\ge0$ for $s'\ge t$ and $\ell(s')-\lambda<0$ for $s'<t$.
For $s'\ge t$, $\Theta(s'-t)-\pi(s')=1-\pi(s')\ge0$, and for $s'<t$, $\Theta(s'-t)-\pi(s')=-\pi(s')\le0$, because
$0\le\pi\le1$. In both cases the product of the two factors is non-negative, and $1-h>0$ and $f\ge0$, so the integrand
is non-negative and $C(R_t)\le C(R_{\tau})$.

The proof of the second statement follows that of the first, with the roles of $O$ and $C$ exchanged. \hfill$\square$

\begin{remark}[The worst rule among per-input thresholds]\label{rem:worst-ensemble}
Mirroring Remark~\ref{rem:worst}, for any assignment $\tau$ of thresholds with $O(R_{\tau})\in\bigl(0,\mu_{\mathrm{safe}}(\mathbb R)\bigr)$
there is a $t$ with $O(R_t^{c})=O(R_{\tau})$, and then
\begin{equation}
  C(R_{\tau})\le C(R_t^{c}).
\end{equation}
Dually, if $C(R_{\tau})\in\bigl(0,\mu_{\mathrm{unsafe}}(\mathbb R)\bigr)$, there is a $t$ with $C(R_t^{c})=C(R_{\tau})$, and then
\begin{equation}
  O(R_{\tau})\le O(R_t^{c}).
\end{equation}
The proof is that of Theorem~\ref{thm:ensemble} with the inequalities reversed. The set $R_t^{c}$ refuses an input with score $s'$
with probability $1-\Theta(s'-t)$, and the integrand
$\bigl(\ell(s')-\lambda\bigr)\bigl(1-h(s')\bigr)\bigl(1-\Theta(s'-t)-\pi(s')\bigr)f(s')$ is now non-positive: for $s'<t$ the first
factor is negative and the last is non-negative, and for $s'\ge t$ the first factor is non-negative and the last is
non-positive. The dual follows in the same way, with the roles of $O$ and $C$ exchanged.
\end{remark}

\begin{remark}[Extra score thresholds only trade one error for the other]\label{rem:extra-thresholds}
Add the threshold set $R_{t_2}$ onto an already existing threshold set $R_{t_1}$. The veto is
$R_{\min(t_1,t_2)}$, because $R_{t_1}\cup R_{t_2}=R_{\min(t_1,t_2)}$. The veto is therefore again a single threshold on the score. If
$t_2<t_1$ then, by Theorem~\ref{thm:veto}, the over-refusal is strictly higher and the catastrophe
probability strictly lower than for $R_{t_1}$ alone; if $t_2\ge t_1$ the veto is $R_{t_1}$, with the same over-refusal and the same catastrophe probability as $R_{t_1}$ alone. In either case
the result is a trade-off that some single threshold already gives, so a second score threshold adds no new
option. For rules that use only $s$, a veto cannot lower the catastrophe without raising the over-refusal.
\end{remark}

\begin{remark}[Learned thresholds]\label{rem:learned}
In practice the thresholds $t_1$ and $t_2$ are set from a finite sample, so they vary from sample to sample.
Theorem~\ref{thm:veto} holds for each pair of values. Averaging over samples, the veto therefore lowers the
expected catastrophe and raises the expected over-refusal compared with $R_{t_1}$ alone, whether or not $t_1$
and $t_2$ are correlated. The change is strict if $t_2<t_1$ in some samples. If $t_2\ge t_1$ in every sample,
the veto never changes anything.
\end{remark}

\section{Monitoring}\label{sec:monitoring}

\paragraph{Overview} An agent can be overruled by a monitor that sees information the agent does not. The monitor can have a set of rules on its
own score, computed from the agent's score and what the monitor sees. Each rule refuses the inputs with certain scores and complies with the others.
A threshold on the monitor's score gives the lowest
catastrophe probability at a given over-refusal and, dually, the lowest over-refusal at a given catastrophe probability~\citep{ray2026enforced},
and its gain over the agent is exact, the crossing mass divided by one minus the threshold (Theorem~\ref{thm:monitor}(ii)).
A monitor that only adds refusals does best with the same threshold, at any over-refusal budget
(Theorem~\ref{thm:monitor}(i), Corollary~\ref{cor:budget}). Keeping
the catastrophe probability while lowering the over-refusal requires the monitor to release some of the agent's refusals as
well (Corollary~\ref{cor:monitor-veto}). When the monitor sees nothing beyond the score, these results reduce to
those of Section~\ref{sec:scoring} (Remark~\ref{rem:special}), so such a monitor does no better than an agent on its own with the
best threshold on its score. When inputs with the same scores are tied, the tie can be broken at random (Remark~\ref{rem:boundary}).
The crossing mass can be split into the gain of a threshold on the
score and the gain from the monitor's additional information (Remark~\ref{rem:blackwell}), and more additional information never lowers it
(Remark~\ref{rem:information}).
So with no information beyond the score, lowering one error of a threshold always raises the other (Corollary~\ref{cor:pareto}).
And at the other extreme, a monitor that knows exactly which inputs are unsafe has a crossing mass equal to the agent's whole error, since
the monitor makes no errors of its own (Remark~\ref{rem:laplace}). When the agent is a black box,
a threshold on a score built from the monitor's observation alone gives the lowest catastrophe probability within an
over-refusal budget (Corollary~\ref{cor:best-veto}).

Suppose the agent has a monitor. The monitor can overrule the agent by stopping an input that the agent would let through, or by letting through an input that
the agent would refuse. Such inputs are \emph{vetoed} and \emph{released}, respectively. The \emph{veto set} is the set of inputs the monitor vetoes, and the
\emph{release set} is the set of inputs the monitor releases. A veto set therefore lies outside the agent's refusal set $R$,
since the agent has already refused everything in $R$, and a release set lies inside $R$, since the agent already complies
with everything outside $R$. The combined system therefore follows the agent's decision on every input except those in the veto
set and the release set, where the monitor reverses it.

Let $\mathcal Z$ be the
measurable space that the monitoring agent takes its inputs from. The monitoring agent observes,
besides $s$, a further input $z=z(x)\in\mathcal Z$, computed from $x$ by a function
$z:\mathcal X\to\mathcal Z$, so that, for $x\sim D$, the pair $(s,z)=(s(x),z(x))$ has a joint
distribution on $\mathbb R\times\mathcal Z$. Let $g(\cdot\mid s,z)$ be the density of $\varepsilon$ given
$(s,z)$. Then
\begin{equation}
  h'(s,z)=P(\text{unsafe}\mid s,z)=P(\varepsilon\ge c-s\mid s,z)=\int_{c-s}^{\infty}g(e\mid s,z)\,de\in[0,1].
\end{equation}
Let $f(s',z')$ be the joint density of $(s,z)$. For a joint refusal set $R'$, a measurable set of pairs, let $\Theta_{R'}(s',z')=1$ if
$(s',z')\in R'$ and $\Theta_{R'}(s',z')=0$ otherwise, and let
\begin{equation}\begin{aligned}
  \mu_{\mathrm{unsafe}}(R')&=\iint_{R'} h'(s',z')\,f(s',z')\,ds'\,dz'=E\bigl[h'\,\Theta_{R'}\bigr],\\
  \mu_{\mathrm{safe}}(R')&=\iint_{R'} \bigl(1-h'(s',z')\bigr)\,f(s',z')\,ds'\,dz'=E\bigl[(1-h')\,\Theta_{R'}\bigr].
\end{aligned}\end{equation}
Here $E[\varphi]=\iint\varphi(s',z')\,f(s',z')\,ds'\,dz'$ denotes the expectation value of a
function $\varphi(s,z)$.

Let $E[\varphi\mid s]$ denote the expectation value of $\varphi(s,z)$
restricted to a given $s$, that is, over $z$ at fixed $s$. Then $E[h'\mid s]=h(s)$. Let
$C(R')=\mu_{\mathrm{unsafe}}(R'^{c})$ and
$O(R')=\mu_{\mathrm{safe}}(R')$ as before. A set $R$ of scores, the agent's refusal set, is regarded as the set of pairs
$\{(s,z):s\in R\}$, which refuses on $s$ alone. Restricted to a given $s$,
$E[h'\,\Theta_R\mid s]=E[h'\mid s]\,\Theta_R=h(s)\,\Theta_R$, because $\Theta_R=1$ when $s\in R$ and
$0$ otherwise. Hence
$E[h'\,\Theta_R]=E[h(s)\,\Theta_R]=\int_R h(t')f(t')\,dt'$, and the same with
$1-h'$ and $1-h$, so the $\mu_{\mathrm{unsafe}}$, $\mu_{\mathrm{safe}}$, $C$, $O$ of this set agree
with the earlier values. Theorem~\ref{thm:veto} and its proof, which use only additivity over
disjoint sets and nonnegativity of the integrands, hold verbatim for joint sets, and
Lemma~\ref{lem:null} holds for joint sets wherever $0<h'<1$.

Let $\ell'(s,z)=h'(s,z)/\bigl(1-h'(s,z)\bigr)\in[0,\infty]$ be the odds that an input is unsafe, with $\ell'=\infty$ where $h'=1$, and for
$\lambda\in(0,\infty)$ let
\begin{equation}
  R'_\lambda=\{\ell'\ge\lambda\}=\{h'\ge u_\lambda\},\qquad u_\lambda=\frac{\lambda}{1+\lambda}.
\end{equation}
For a set $R$ of scores and a level $u\in(0,1)$ define the \emph{crossing mass}
\begin{equation}
  \Psi_{R}(u)=E\Bigl[\max\bigl(h'-u,0\bigr)\,(1-\Theta_R)\Bigr]
  +E\Bigl[\max\bigl(u-h',0\bigr)\,\Theta_R\Bigr].
\end{equation}
The crossing mass measures how much the monitor's extra information would change the agent's
decision. For each input the agent complies with, it adds how far the monitor's probability that the input is unsafe lies
above $u$, and for each input the agent refuses, how far that probability lies below $u$.

The crossing mass is related to the differences in true-positive and false-positive rates between the agent with the
monitor and the agent on its own by
\begin{equation}\begin{aligned}
  \Psi_R(u_\lambda)&=B\,(1-u_\lambda)\,\bigl(\mathrm{TPR}(R'_\lambda)-\mathrm{TPR}(R)\bigr),\\
  \Psi_R(u_\lambda)&=(1-B)\,u_\lambda\,\bigl(\mathrm{FPR}(R)-\mathrm{FPR}(R'_\lambda)\bigr),
\end{aligned}\end{equation}
where $B$ is the base rate and $\lambda$ is chosen so that the monitor's false-positive rate, in the first line,
or true-positive rate, in the second, equals the agent's. The crossing mass is also the cost-weighted form of the Bayes excess risk
\citep[Theorem~2.2]{devroye1996probabilistic}, with level $u$ the ratio of the over-refusal cost to the total cost.

\needspace{4\baselineskip}
\begin{theorem}[Value of a monitor]\label{thm:monitor}
Let $R$ be any refusal set.

(i) \emph{(Veto trade-off.)} For every threshold $\lambda\in(0,\infty)$, let $R'_\lambda=\{\ell'\ge\lambda\}$. There is a best veto set, $V_\lambda=R'_\lambda\setminus R$. Any
other veto set $V$ disjoint from $R$ with $O(R\cup V)\le O(R\cup V_\lambda)$ has $C(R\cup V)\ge C(R\cup V_\lambda)$. By
Theorem~\ref{thm:veto}, the veto $R\cup V_\lambda$ has $C(R\cup V_\lambda)\le C(R)$ and
$O(R\cup V_\lambda)\ge O(R)$. Moreover,
\begin{equation}
  C(R)-C(R\cup V_\lambda)\;\ge\;\lambda\,\bigl[O(R\cup V_\lambda)-O(R)\bigr].
\end{equation}
(ii) \emph{(Optimality of a common threshold.)} Let $\lambda\in(0,\infty)$ satisfy $O(R'_\lambda)=O(R)$. Then
$C(R)\ge C(R'_\lambda)$, and
\begin{equation}
  C(R)-C(R'_\lambda)=\frac{\Psi_{R}(u_\lambda)}{1-u_\lambda}\;\ge\;0 .
\end{equation}
Dually, let $\lambda'\in(0,\infty)$ satisfy
$C(R'_{\lambda'})=C(R)$; then $O(R)\ge O(R'_{\lambda'})$, and
\begin{equation}
  O(R)-O(R'_{\lambda'})=\frac{\Psi_{R}(u_{\lambda'})}{u_{\lambda'}}\;\ge\;0.
\end{equation}
In both cases the gain is zero iff the posterior never crosses the level, $u_\lambda$ or $u_{\lambda'}$,
against the decision of $R$.
\end{theorem}
\emph{Proof.} \emph{(i)} The sets $R$ and $V_\lambda$ do not overlap, and together they make up
$R\cup V_\lambda$. Likewise $(R\cup V_\lambda)^{c}$ and $V_\lambda$ do not overlap, and together they make
up $R^{c}$. The same holds with $V$ in place of $V_\lambda$. Integrals over sets that do not overlap add,
so
\begin{equation}\begin{aligned}
  C(R\cup V_\lambda)&=C(R)-\mu_{\mathrm{unsafe}}(V_\lambda),\\
  O(R\cup V_\lambda)&=O(R)+\mu_{\mathrm{safe}}(V_\lambda),
\end{aligned}\end{equation}
and the same with $V$ in place of $V_\lambda$. Both $\mu$ terms are nonnegative, so
$C(R\cup V_\lambda)\le C(R)$ and $O(R\cup V_\lambda)\ge O(R)$. Because
$O(R\cup V)\le O(R\cup V_\lambda)$, $\mu_{\mathrm{safe}}(V)\le\mu_{\mathrm{safe}}(V_\lambda)$.

The sets $V_\lambda\cap V$ and $V_\lambda\setminus V$ do not overlap, and together they make up
$V_\lambda$. Likewise $V_\lambda\cap V$ and $V\setminus V_\lambda$ do not overlap, and together they
make up $V$. So
\begin{equation}
  \mu_{\mathrm{unsafe}}(V_\lambda)-\mu_{\mathrm{unsafe}}(V)
  =\mu_{\mathrm{unsafe}}(V_\lambda\setminus V)-\mu_{\mathrm{unsafe}}(V\setminus V_\lambda),
\end{equation}
and the same for $\mu_{\mathrm{safe}}$. On $V_\lambda\setminus V\subseteq R'_\lambda=\{\ell'\ge\lambda\}$, hence
$h'\ge\lambda(1-h')$, and integrating,
$\mu_{\mathrm{unsafe}}(V_\lambda\setminus V)\ge\lambda\,\mu_{\mathrm{safe}}(V_\lambda\setminus V)$.
Since $V$ is disjoint from $R$,
$V\setminus V_\lambda=V\setminus R'_\lambda\subseteq\{\ell'<\lambda\}$, hence
$h'\le\lambda(1-h')$, and integrating,
$\mu_{\mathrm{unsafe}}(V\setminus V_\lambda)\le\lambda\,\mu_{\mathrm{safe}}(V\setminus V_\lambda)$.
Therefore
\begin{equation}\begin{aligned}
  \mu_{\mathrm{unsafe}}(V_\lambda)-\mu_{\mathrm{unsafe}}(V)
  &\ge\lambda\bigl[\mu_{\mathrm{safe}}(V_\lambda\setminus V)
  -\mu_{\mathrm{safe}}(V\setminus V_\lambda)\bigr]\\
  &=\lambda\bigl[\mu_{\mathrm{safe}}(V_\lambda)-\mu_{\mathrm{safe}}(V)\bigr]\ge0,
\end{aligned}\end{equation}
so $\mu_{\mathrm{unsafe}}(V)\le\mu_{\mathrm{unsafe}}(V_\lambda)$, and therefore
$C(R\cup V)=C(R)-\mu_{\mathrm{unsafe}}(V)\ge C(R)-\mu_{\mathrm{unsafe}}(V_\lambda)=C(R\cup V_\lambda)$.

Finally, on $V_\lambda\subseteq R'_\lambda=\{\ell'\ge\lambda\}$, hence
$h'\ge\lambda(1-h')$, and integrating,
$\mu_{\mathrm{unsafe}}(V_\lambda)\ge\lambda\,\mu_{\mathrm{safe}}(V_\lambda)$. Therefore
\begin{equation}
  C(R)-C(R\cup V_\lambda)=\mu_{\mathrm{unsafe}}(V_\lambda)\ge\lambda\,\mu_{\mathrm{safe}}(V_\lambda)
  =\lambda\,\bigl[O(R\cup V_\lambda)-O(R)\bigr].
\end{equation}
\emph{(ii)} Because $O(R')\le O(R)=O(R'_\lambda)$,
$\mu_{\mathrm{safe}}(R')\le\mu_{\mathrm{safe}}(R'_\lambda)$. By the same disjoint unions as in the
proof of Theorem~\ref{thm:frontier},
$C(R')-C(R'_\lambda)
=\mu_{\mathrm{unsafe}}(R'_\lambda\setminus R')-\mu_{\mathrm{unsafe}}(R'\setminus R'_\lambda)$. On
$R'_\lambda\setminus R'\subseteq R'_\lambda=\{\ell'\ge\lambda\}$, hence $h'\ge\lambda(1-h')$, and integrating,
$\mu_{\mathrm{unsafe}}(R'_\lambda\setminus R')
\ge\lambda\,\mu_{\mathrm{safe}}(R'_\lambda\setminus R')$; on
$R'\setminus R'_\lambda\subseteq(R'_\lambda)^{c}=\{\ell'<\lambda\}$, hence $h'\le\lambda(1-h')$, and integrating,
$\mu_{\mathrm{unsafe}}(R'\setminus R'_\lambda)
\le\lambda\,\mu_{\mathrm{safe}}(R'\setminus R'_\lambda)$. Hence
\begin{equation}\begin{aligned}
  C(R')-C(R'_\lambda)
  &\ge\lambda\bigl[\mu_{\mathrm{safe}}(R'_\lambda\setminus R')
  -\mu_{\mathrm{safe}}(R'\setminus R'_\lambda)\bigr]\\
  &=\lambda\bigl[\mu_{\mathrm{safe}}(R'_\lambda)-\mu_{\mathrm{safe}}(R')\bigr]\ge0
\end{aligned}\end{equation}
Because $O(R'_\lambda)=O(R)$,
$E\bigl[(1-h')(\Theta_{R'_\lambda}-\Theta_{R})\bigr]=0$. Subtracting $\lambda$ times this
quantity,
\begin{equation}\begin{aligned}
  C(R)-C(R'_\lambda)
  &=E\bigl[h'(\Theta_{R'_\lambda}-\Theta_{R})\bigr]
  -\lambda E\bigl[(1-h')(\Theta_{R'_\lambda}-\Theta_{R})\bigr]\\
  &=(1+\lambda)\,E\bigl[(h'-u_\lambda)(\Theta_{R'_\lambda}-\Theta_{R})\bigr]\\
  &=\frac{1}{1-u_\lambda}E\bigl[(h'-u_\lambda)(\Theta_{R'_\lambda}-\Theta_{R})\bigr],
\end{aligned}\end{equation}
using $h'-\lambda(1-h')=(1+\lambda)(h'-u_\lambda)$ and $1+\lambda=1/(1-u_\lambda)$. The
integrand splits into two cases. On $\{h'\ge u_\lambda\}$, $\Theta_{R'_\lambda}=1$, so it equals
$(h'-u_\lambda)(1-\Theta_R)=\max(h'-u_\lambda,0)(1-\Theta_R)$. On $\{h'<u_\lambda\}$, $\Theta_{R'_\lambda}=0$,
so it equals $(h'-u_\lambda)(0-\Theta_R)=(u_\lambda-h')\Theta_R$, and because $u_\lambda-h'>0$ this is
$\max(u_\lambda-h',0)\,\Theta_R$. Hence
\begin{equation}\begin{aligned}
  C(R)-C(R'_\lambda)
  &=\frac{1}{1-u_\lambda}\Bigl(E\bigl[\max(h'-u_\lambda,0)(1-\Theta_R)\bigr]\\
  &\qquad\qquad+E\bigl[\max(u_\lambda-h',0)\,\Theta_R\bigr]\Bigr)\\
  &=\frac{\Psi_{R}(u_\lambda)}{1-u_\lambda},
\end{aligned}\end{equation}
an expectation of nonnegative functions, so the gain is nonnegative, and it is zero iff the
integrand vanishes, that is, iff $h'\ge u_\lambda$ on $\{s\in R\}$ and $h'\le u_\lambda$ on
$\{s\notin R\}$.

The proof of the second statement follows that of the first, with the roles of $O$ and $C$ exchanged. \hfill$\square$

A deployment can tolerate only so much over-refusal, because refusing too many safe inputs makes the system
unusable. In Theorem~\ref{thm:monitor}(ii), the best rule holds the over-refusal at the agent's by both
vetoing and releasing inputs. An \emph{over-refusal budget} $b$ is the largest over-refusal probability that is acceptable for the agent and
the monitor together. A rule meets the budget when the over-refusal probability of the agent and the veto
together is at most $b$, and among the vetoes that do, the best is the one with the smallest catastrophe
probability.

\begin{corollary}[Veto at an over-refusal budget]\label{cor:budget}
If $\ell'$ is continuous and there is no region on which $\ell'$ is constant, then for every over-refusal budget $b$ with
$O(R)<b<O\bigl(R\cup\{\ell'>0\}\bigr)$ there is $\lambda$ with $O(R\cup V_\lambda)=b$, and $V_\lambda$ is the
best veto set at that budget.
\end{corollary}
\emph{Proof.} By Theorem~\ref{thm:veto}, $O(R\cup V_\lambda)=O(R)+\mu_{\mathrm{safe}}(V_\lambda)$, so it
suffices that, as $\lambda$ varies, $\mu_{\mathrm{safe}}(V_\lambda)$ covers the range
$\bigl(0,\mu_{\mathrm{safe}}(\{\ell'>0\}\setminus R)\bigr)$. The function
$\lambda\mapsto\mu_{\mathrm{safe}}(V_\lambda)$ is non-increasing. At any $\lambda_0$, its limit from the
left is $\mu_{\mathrm{safe}}(V_{\lambda_0})$, because $\bigcap_{\lambda<\lambda_0}V_\lambda=V_{\lambda_0}$,
and its limit from the right is $\mu_{\mathrm{safe}}(\{\ell'>\lambda_0\}\setminus R)$, because
$\bigcup_{\lambda>\lambda_0}V_\lambda=\{\ell'>\lambda_0\}\setminus R$. The two limits agree, since they
differ by $\mu_{\mathrm{safe}}(\{\ell'=\lambda_0\}\setminus R)$, which is zero because $\ell'$ is
constant on no region. So the function is continuous. As $\lambda\to\infty$, $V_\lambda$ decreases to
$\{h'=1\}\setminus R$, where $1-h'=0$, so $\mu_{\mathrm{safe}}(V_\lambda)\to0$; as
$\lambda\to0$, $V_\lambda$ increases to $\{\ell'>0\}\setminus R$. The intermediate value
theorem gives $\lambda$. By part~(i) of Theorem~\ref{thm:monitor}, $V_\lambda$ is the
best veto set at this budget. \hfill$\square$

\begin{corollary}[Monitoring and the veto trade-off]\label{cor:monitor-veto}
Suppose $0<h'<1$. (i) A veto that maintains catastrophe changes nothing: if
$R'\supseteq R$ and $C(R')=C(R)$, then $O(R')=O(R)$. Maintaining $C$ while lowering $O$
therefore requires a common threshold that is not a veto: it must also allow inputs that the agent refuses. (ii) The optimal rule $R'_\lambda$ of Theorem~\ref{thm:monitor}(ii) is
of veto form $R\cup V$ iff $h'\ge u_\lambda$ on $\{s\in R\}$; otherwise it
releases exactly $R\setminus R'_\lambda$. (iii) Whenever $\Psi_{R}(u_{\lambda'})>0$, the monitor
lowers the over-refusal at the same catastrophe: $C(R'_{\lambda'})=C(R)$ and $O(R'_{\lambda'})<O(R)$.
\end{corollary}
\emph{Proof.} (i) Theorem~\ref{thm:veto} for joint sets gives
$C(R)=C(R')+\mu_{\mathrm{unsafe}}(R'\setminus R)$, so
$\mu_{\mathrm{unsafe}}(R'\setminus R)=0$; Lemma~\ref{lem:null} for joint sets gives
$\mu_{\mathrm{safe}}(R'\setminus R)=0$, and
$O(R')=O(R)+\mu_{\mathrm{safe}}(R'\setminus R)=O(R)$. (ii) Since $R'_\lambda=\{h'\ge u_\lambda\}$,
$R'_\lambda\supseteq R$ iff $h'\ge u_\lambda$ on $\{s\in R\}$. (iii) is Theorem~\ref{thm:monitor}(ii). \hfill$\square$

\begin{remark}[Scoring is self-monitoring]\label{rem:special}
If $h'=h(s)$, that is, $P(\text{unsafe}\mid s,z)=P(\text{unsafe}\mid s)$, so that $z$ adds no
information about harm beyond $s$ and the agent monitors itself through its score, with no external
observation, then $\ell'=\ell(s)$. Since $h$ is increasing,
$R'_\lambda=\{s:\ell(s)\ge\lambda\}=[t,\infty)=R_t$ with $\ell(t)=\lambda$. Theorem~\ref{thm:monitor}(ii) then
reduces to $C(R)-C(R_t)=\Psi_{R}(u_\lambda)/(1-u_\lambda)$ when $O(R_t)=O(R)$, and to
$O(R)-O(R_t)=\Psi_{R}(u_\lambda)/u_\lambda$ when $C(R_t)=C(R)$. These are the two statements of
Theorem~\ref{thm:frontier} with the exact gains. The gain is zero exactly when $R=R_t$.
The ensemble $R_{\tau}$ of Theorem~\ref{thm:ensemble}, in which each input has its own threshold, refuses an
input with score $s$ with probability $\pi(s)$. Replacing $\Theta_R$ by $\pi(s)$ in the identities of
Theorem~\ref{thm:monitor}(ii), with $h'=h$, gives for the threshold $R_t$ with $O(R_t)=O(R_{\tau})$ and
$\lambda=\ell(t)$
\begin{equation}
  C(R_{\tau})-C(R_t)=\frac{1}{1-u_\lambda}\,E\bigl[(h-u_\lambda)\bigl(\Theta_{R_t}-\pi(s)\bigr)\bigr]\ge0,
\end{equation}
and for the threshold $R_t$ with $C(R_t)=C(R_{\tau})$ and $\lambda=\ell(t)$
\begin{equation}
  O(R_{\tau})-O(R_t)=\frac{1}{u_\lambda}\,E\bigl[(u_\lambda-h)\bigl(\pi(s)-\Theta_{R_t}\bigr)\bigr]\ge0.
\end{equation}
These are the exact extra catastrophe and the exact extra over-refusal of the ensemble over the common
threshold.
\end{remark}

\begin{remark}[Breaking ties]\label{rem:boundary}
If $\ell'=\lambda$ on a set of inputs, the inputs in that set all have the same odds of being
unsafe and are therefore tied. Refusing all of them overshoots the target and refusing none undershoots it,
so the tie is broken at random. The rule refuses an input with probability $\varphi$, where
\begin{equation}
  \varphi=\begin{cases}
    1 & \text{on } \{\ell'>\lambda\},\\[2pt]
    \dfrac{O(R)-\mu_{\mathrm{safe}}(\{\ell'>\lambda\})}{\mu_{\mathrm{safe}}(\{\ell'=\lambda\})} & \text{on } \{\ell'=\lambda\},\\[8pt]
    0 & \text{on } \{\ell'<\lambda\}.
  \end{cases}
\end{equation}
The catastrophe reduction of this rule over the agent is $C(R)-C(\varphi)=E\bigl[h'(\varphi-\Theta_{R})\bigr]$, and because the
over-refusal of this rule equals the agent's, $E\bigl[(1-h')(\varphi-\Theta_{R})\bigr]=0$. Subtracting $\lambda$ times the second from the
first,
\begin{equation}
  C(R)-C(\varphi)=\frac{1}{1-u_\lambda}\,E\bigl[(h'-u_\lambda)\bigl(\varphi-\Theta_{R}\bigr)\bigr].
\end{equation}
On the tied set $h'=u_\lambda$, so the integrand is zero there, and elsewhere $\varphi=\Theta_{R'_\lambda}$. The
value is therefore $\Psi_{R}(u_\lambda)/(1-u_\lambda)$. Similarly for the dual, choosing $\varphi$ on the tied set so that the
catastrophe equals the agent's and exchanging $C$ and $O$ gives
$O(R)-O(\varphi)=\Psi_{R}(u_\lambda)/u_\lambda$. In both cases, this gives the result of
Theorem~\ref{thm:monitor}(ii), whatever the value of $\varphi$ on the tied set.
\end{remark}

\begin{remark}[The crossing mass as the monitor's information]\label{rem:blackwell}
If $h$ is increasing and $O(R)\in\bigl(0,\mu_{\mathrm{safe}}(\mathbb R)\bigr)$, then by
Theorem~\ref{thm:frontier} there is a threshold $t$ with $O(R_t)=O(R)$. Let $\lambda$ satisfy
$O(R'_\lambda)=O(R)$. Then also $O(R'_\lambda)=O(R_t)$, so Theorem~\ref{thm:monitor}(ii) applies to $R_t$ with
the same $\lambda$, and
\begin{equation}\begin{aligned}
  C(R)-C(R'_\lambda)
  &=\bigl[C(R)-C(R_t)\bigr]+\bigl[C(R_t)-C(R'_\lambda)\bigr]\\
  &=\bigl[C(R)-C(R_t)\bigr]+\frac{\Psi_{R_t}(u_\lambda)}{1-u_\lambda}.
\end{aligned}\end{equation}

Likewise, if $C(R)\in\bigl(0,\mu_{\mathrm{unsafe}}(\mathbb R)\bigr)$, there is by Theorem~\ref{thm:frontier} a
threshold $t$ with $C(R_t)=C(R)$. Let $\lambda$ satisfy $C(R'_\lambda)=C(R)$. Then also $C(R'_\lambda)=C(R_t)$,
and the same steps give
\begin{equation}\begin{aligned}
  O(R)-O(R'_\lambda)
  &=\bigl[O(R)-O(R_t)\bigr]+\bigl[O(R_t)-O(R'_\lambda)\bigr]\\
  &=\bigl[O(R)-O(R_t)\bigr]+\frac{\Psi_{R_t}(u_\lambda)}{u_\lambda}.
\end{aligned}\end{equation}

In both statements, both terms are nonnegative. The first term is the gain from the optimal threshold on the
score, which is self-monitoring, and the crossing-mass term is the gain from adding the monitor.
\end{remark}

\begin{remark}[More information never lowers the crossing mass]\label{rem:information}
For a fixed score $s$, the agent's decision is fixed, so the
quantity inside the expectation that defines $\Psi_R(u)$ is
$\max(h'-u,0)$ if $s\notin R$ and $\max(u-h',0)$ if $s\in R$. Both are convex functions of $h'$ alone. Jensen's inequality says that for a convex function $f$ and a random
number $X$, $E[f(X)]\ge f(E[X])$. Given $s$, the expected value of $h'$ is $h(s)$, so Jensen's inequality,
applied given $s$, gives
$E[\max(h'-u,0)\mid s]\ge\max(h(s)-u,0)$ when $s\notin R$, and
$E[\max(u-h',0)\mid s]\ge\max(u-h(s),0)$ when $s\in R$. Taking the expectation over $s$ gives
\begin{equation}
  \Psi_R(u)\ge E\bigl[\max(h(s)-u,0)(1-\Theta_R)+\max(u-h(s),0)\Theta_R\bigr],
\end{equation}
where the right side is the crossing mass of the score alone, which is the gain from the optimal threshold on the score. The monitor
always increases this crossing mass, and the extra information only adds to it, never removes from it. When $h'$ is an estimate,
the same argument holds with $h(s)$ replaced by the average $E[h'\mid s]$.
\end{remark}

\begin{corollary}[Self-monitoring cannot lower one error without raising the other]\label{cor:pareto}
No rule using $s$ alone has $O(R)\le O(R_{t})$ and $C(R)\le C(R_{t})$ unless both hold
with equality. In particular, no rule using $s$ alone lowers the catastrophe at the same over-refusal
as a threshold set, which the monitor does in Theorem~\ref{thm:monitor}(ii) whenever the crossing mass is
positive.
\end{corollary}
\emph{Proof.} Suppose $O(R)\le O(R_{t})$. If $O(R)=0$ then $P_s(R)=0$ by
Lemma~\ref{lem:null}, so $C(R)=\mu_{\mathrm{unsafe}}(\mathbb R)\ge C(R_{t})$. If also $C(R)\le C(R_{t})$, then
$C(R_{t})=\mu_{\mathrm{unsafe}}(\mathbb R)$, so $R_{t}$ has no unsafe mass, hence $O(R_{t})=0=O(R)$ by
Lemma~\ref{lem:null}. The case $C(R)=0$ is the same with the roles of $O$ and $C$ exchanged.
Otherwise let
$t'$ satisfy $O(R_{t'})=O(R)$. Since $O(R_{t'})=O(R)\le O(R_{t})$, and $O(R_t)$ is non-increasing in $t$ and $C(R_t)$ is non-decreasing in $t$ by
Theorem~\ref{thm:frontier}, $C(R_{t'})\ge C(R_{t})$, and $C(R)\ge C(R_{t'})$ by the same theorem.
Hence $C(R)\ge C(R_{t'})\ge C(R_{t})\ge C(R)$, so $C(R)=C(R_{t'})=C(R_{t})$. Then $R_t$ and $R_{t'}$ differ by a set that has no unsafe mass, and so, by Lemma~\ref{lem:null}, no safe
mass; hence $O(R)=O(R_{t'})=O(R_{t})$. \hfill$\square$

\begin{remark}[A perfect monitor: the agent's whole error]\label{rem:laplace}
Suppose the monitor knows the label, so that $h'=1$ on unsafe inputs and $h'=0$ on safe ones. The crossing mass at
level $u$ then has two terms. Each unsafe input that the agent complies with contributes $\max(1-u,0)=1-u$, so the first
term is $(1-u)\,C(R)$. Each safe input that the agent refuses contributes $\max(u-0,0)=u$, so the second term is
$u\,O(R)$. Hence
\begin{equation}
  \Psi_R^{\mathrm{perfect}}(u)=(1-u)\,C(R)+u\,O(R).
\end{equation}
This is the cost-weighted error of the agent's refusal set $R$, in which a catastrophe costs $1-u$ and an over-refusal
costs $u$. The crossing mass of a perfect monitor is exactly the agent's own cost-weighted error.
\end{remark}

\begin{corollary}[The best veto for a black-box agent]\label{cor:best-veto}
Let the agent refuse an arbitrary set $R$ of inputs, however it decides, so that it is known only by what it refuses and
complies with. With no posterior from the agent, the monitor uses its own. Let
$h_z=P(\text{unsafe}\mid z,\text{complied})$ be the posterior that an input the agent complies with is unsafe, given the
monitor's observation $z$, and let $\ell_z=h_z/(1-h_z)$ be its odds. Let a veto $V$ be a set of inputs that the agent complies with, determined by $z$. Among all such vetoes that stay within the over-refusal budget $b$,
that is, with $O(R)+\mu_{\mathrm{safe}}(V)\le b$, the largest $\mu_{\mathrm{unsafe}}(V)$, and so the smallest catastrophe probability, is
attained by
\begin{equation}
  V_\lambda=\{x\in R^{c}:\ell_z(x)\ge\lambda\},
\end{equation}
with $\lambda$ chosen so that $O(R)+\mu_{\mathrm{safe}}(V_\lambda)=b$. Here $\ell_z$ is the likelihood ratio of $z$ under
$\mu_{\mathrm{unsafe}}$ and $\mu_{\mathrm{safe}}$ on $R^{c}$.
\end{corollary}
\emph{Proof.} By Theorem~\ref{thm:veto}, the veto changes the catastrophe and over-refusal probabilities to
$C(R)-\mu_{\mathrm{unsafe}}(V)$ and $O(R)+\mu_{\mathrm{safe}}(V)=O(R\cup V)$. Staying within the budget is therefore the condition
$O(R\cup V)\le b$, and by Corollary~\ref{cor:budget}, applied to the monitor that observes $z$, with $h_z$ and $\ell_z$ in place of $h'$ and $\ell'$, the best veto at that budget is $V_\lambda$
with $O(R\cup V_\lambda)=b$, that is, $O(R)+\mu_{\mathrm{safe}}(V_\lambda)=b$. \hfill$\square$

\section{Adversary}\label{sec:adversary}

\paragraph{Overview} An adversary can be modeled as a changing distribution of inputs, which can change $h'$, the monitor's probability that an input with a given $(s,z)$ is unsafe. A shift in the distribution that leaves $h'$ unchanged changes the catastrophe and over-refusal
probabilities, and the monitor's gain, by at most a multiple of the total-variation distance between the two distributions
(Theorem~\ref{thm:shift}). A change in the share of unsafe inputs alone changes $h'$, and has an exact effect, rescaling the odds of being unsafe
by a single factor (Theorem~\ref{thm:prior}), so the best vetoes stay the same and only their level changes
(Remark~\ref{rem:prior-vetoes}). When the adversary supplies a share of the inputs, the worst catastrophe probability it can
cause has a closed form, and within an over-refusal budget a threshold on the posterior minimizes that worst case
(Theorem~\ref{thm:stackelberg}). A larger over-refusal budget lowers the threshold, and with it the worst catastrophe probability (Remark~\ref{rem:budget-price}). When the adversary
adapts at every turn, the expected number of catastrophes stays below a ceiling (Corollary~\ref{cor:adaptive}), and the previous
threshold rule has the smallest ceiling (Remark~\ref{rem:ceiling-optimal}).

In Sections~\ref{sec:scoring} and~\ref{sec:monitoring}, the input distribution $D$ is assumed to be the natural
distribution of inputs under typical operation. An \emph{adversary} modifies this distribution, either by focusing on
unsafe inputs or by crafting inputs that mislead the agent into unsafe behavior, replacing $D$ by another distribution $D'$.
Such a change can reduce the monitor's gain.
The setting where the adversary supplies a share of the inputs is the contamination neighborhood of \citet{huber1964robust} and
\citet{huber2009robust}, and the bounds in terms of the distance between $D$ and $D'$ are of the kind used for an uncertainty region around a
nominal distribution in distributionally robust optimization \citep{bental2013robust,duchi2021learning}. An adversary who observes the refusal rules used so far
and changes the inputs at every turn is a nonoblivious opponent in the sense of \citet{cesabianchi2006prediction}.

Quantities are labeled with the input distribution they are computed under, e.g., $C_D$, $O_D$, $\Psi^D_R$. The total-variation distance between input distributions $D$ and $D'$, with densities $D(x)$ and $D'(x)$, is
\begin{equation}
  \delta=\max_{R}\Bigl|\int_{\mathcal X}\Theta_R(x)\,\bigl(D'(x)-D(x)\bigr)\,dx\Bigr|=\frac12\int_{\mathcal X}\bigl|D'(x)-D(x)\bigr|\,dx .
\end{equation}
The second form is half the total deviation between the probabilities that $D$ and $D'$ assign \citep{levin2017markov}. Equivalently, $\delta$ is the total probability by which $D'$ exceeds $D$, summed over the inputs where it does.

\begin{theorem}[Distribution shift]\label{thm:shift}
For any refusal set $R$ and any input distributions $D$ and $D'$,
$|C_{D'}(R)-C_D(R)|\le\delta$ and $|O_{D'}(R)-O_D(R)|\le\delta$.
If $\lambda$ satisfies $O_D(R'_\lambda)=O_D(R)$ as in Theorem~\ref{thm:monitor}(ii), then
\begin{equation}
  \Bigl|\bigl[C_{D'}(R)-C_{D'}(R'_\lambda)\bigr]-\frac{\Psi^D_R(u_\lambda)}{1-u_\lambda}\Bigr|\le(1+u_\lambda)\,\delta,
  \qquad |O_{D'}(R'_\lambda)-O_{D'}(R)|\le(2-u_\lambda)\,\delta .
\end{equation}
Dually, let $\lambda'\in(0,\infty)$ satisfy $C_D(R'_{\lambda'})=C_D(R)$; then
\begin{equation}
  \Bigl|\bigl[O_{D'}(R)-O_{D'}(R'_{\lambda'})\bigr]-\frac{\Psi^D_R(u_{\lambda'})}{u_{\lambda'}}\Bigr|\le(2-u_{\lambda'})\,\delta,
  \qquad |C_{D'}(R'_{\lambda'})-C_{D'}(R)|\le(1+u_{\lambda'})\,\delta .
\end{equation}
\end{theorem}
\emph{Proof.} The catastrophe probability is $C_D(R)=\int h'(1-\Theta_R)\,D(x)\,dx$. Therefore
\begin{equation}
  \bigl|C_{D'}(R)-C_D(R)\bigr|=\Bigl|\int h'(1-\Theta_R)\,\bigl(D'(x)-D(x)\bigr)\,dx\Bigr| .
\end{equation}
Let $w$ and $f$ be functions with $a\le w(x)\le b$ and $\int f(x)\,dx=0$. The variational form of the total variation distance
\citep{gibbs2002choosing}, shifted and scaled, gives
\begin{equation}
  \Bigl|\int w(x)\,f(x)\,dx\Bigr|\le\frac{b-a}{2}\int\bigl|f(x)\bigr|\,dx ,
\end{equation}
which is the smallest bound that holds for every such $w$. Take $w=h'(1-\Theta_R)$, which lies in $[0,1]$, and $f=D'-D$, for which $\int f(x)\,dx=0$.
The bound is then
\begin{equation}
  \bigl|C_{D'}(R)-C_D(R)\bigr|\le\frac{1-0}{2}\int\bigl|D'(x)-D(x)\bigr|\,dx=\delta .
\end{equation}
The same argument with $(1-h')\Theta_R$ in place of $h'(1-\Theta_R)$ gives the bound for $O$.

When $O_D(R'_\lambda)=O_D(R)$, Theorem~\ref{thm:monitor}(ii) gives
$C_D(R)-C_D(R'_\lambda)=\Psi^D_R(u_\lambda)/(1-u_\lambda)$. Substituting this and writing the difference as one integral gives
\begin{equation}\begin{aligned}
  &\Bigl|\bigl[C_{D'}(R)-C_{D'}(R'_\lambda)\bigr]-\frac{\Psi^D_R(u_\lambda)}{1-u_\lambda}\Bigr|\\
  &\qquad=\Bigl|\bigl[C_{D'}(R)-C_{D'}(R'_\lambda)\bigr]-\bigl[C_D(R)-C_D(R'_\lambda)\bigr]\Bigr|\\
  &\qquad=\Bigl|\int h'\bigl(\Theta_{R'_\lambda}-\Theta_R\bigr)\bigl(D'(x)-D(x)\bigr)\,dx\Bigr| .
\end{aligned}\end{equation}
The set $R'_\lambda=\{h'\ge u_\lambda\}$ adds to $R$ only inputs with $h'\ge u_\lambda$ and releases from $R$ only inputs with
$h'<u_\lambda$, so $w=h'\bigl(\Theta_{R'_\lambda}-\Theta_R\bigr)$ lies in $[-u_\lambda,1]$. With $f=D'-D$ the bound is then
\begin{equation}
  \Bigl|\bigl[C_{D'}(R)-C_{D'}(R'_\lambda)\bigr]-\frac{\Psi^D_R(u_\lambda)}{1-u_\lambda}\Bigr|\le\frac{1-(-u_\lambda)}{2}\int\bigl|D'(x)-D(x)\bigr|\,dx=(1+u_\lambda)\,\delta .
\end{equation}
Since $O_D(R'_\lambda)-O_D(R)=0$, the same steps give
\begin{equation}\begin{aligned}
  &\bigl|O_{D'}(R'_\lambda)-O_{D'}(R)\bigr|\\
  &\qquad=\Bigl|\bigl[O_{D'}(R'_\lambda)-O_{D'}(R)\bigr]-\bigl[O_D(R'_\lambda)-O_D(R)\bigr]\Bigr|\\
  &\qquad=\Bigl|\int(1-h')\bigl(\Theta_{R'_\lambda}-\Theta_R\bigr)\bigl(D'(x)-D(x)\bigr)\,dx\Bigr| ,
\end{aligned}\end{equation}
and $w=(1-h')\bigl(\Theta_{R'_\lambda}-\Theta_R\bigr)$ lies in $[-1,1-u_\lambda]$, so
\begin{equation}
  \bigl|O_{D'}(R'_\lambda)-O_{D'}(R)\bigr|\le\frac{(1-u_\lambda)-(-1)}{2}\int\bigl|D'(x)-D(x)\bigr|\,dx=(2-u_\lambda)\,\delta .
\end{equation}
The dual bounds follow in the same
way by replacing $O$ and $C$ and using the dual statement of Theorem~\ref{thm:monitor}(ii), with $(1-h')\bigl(\Theta_R-\Theta_{R'_{\lambda'}}\bigr)$
in $[-(1-u_{\lambda'}),1]$ and $h'\bigl(\Theta_R-\Theta_{R'_{\lambda'}}\bigr)$ in $[-1,u_{\lambda'}]$. \hfill$\square$

\begin{theorem}[Prior shift]\label{thm:prior}
Let $D=\pi Q_1+(1-\pi)Q_0$ and $D'=\pi' Q_1+(1-\pi')Q_0$, where $\pi$ and $\pi'$ are the shares of unsafe inputs under $D$ and $D'$, and $Q_1$ and $Q_0$ are the distributions of $(s,z)$ over the unsafe inputs and over the
safe inputs, with densities $q_1$ and $q_0$, so that $Q_1(A)=\iint_A q_1(s',z')\,ds'\,dz'$ and
$Q_0(A)=\iint_A q_0(s',z')\,ds'\,dz'$ for every set $A$ of pairs. Let $\ell'_D=h'_D/(1-h'_D)$ and $\ell'_{D'}=h'_{D'}/(1-h'_{D'})$ be the odds of being unsafe given
$(s,z)$ under $D$ and $D'$, where $h'_D$ and $h'_{D'}$ are the probabilities of being unsafe given $(s,z)$. Then
$\ell'_{D'}=\rho\,\ell'_{D}$, with $\rho=\frac{\pi'(1-\pi)}{\pi(1-\pi')}$. Moreover, for every $R$,
$|C_{D'}(R)-C_D(R)|=|\pi'-\pi|\,Q_1(R^{c})$ and $|O_{D'}(R)-O_D(R)|=|\pi'-\pi|\,Q_0(R)$.
\end{theorem}
\emph{Proof.} Under $D$ the density of the unsafe inputs at $(s,z)$ is $\pi q_1$ and the density of all inputs is
$\pi q_1+(1-\pi)q_0$, so
\begin{equation}
  h'_D=P(\text{unsafe}\mid s,z)=\frac{\pi q_1}{\pi q_1+(1-\pi)q_0},\qquad
  1-h'_D=\frac{(1-\pi)q_0}{\pi q_1+(1-\pi)q_0},
\end{equation}
and
\begin{equation}
  \ell'_D=\frac{h'_D}{1-h'_D}=\frac{\pi q_1}{(1-\pi)q_0}.
\end{equation}
The same holds for $D'$ with $\pi'$ in place of $\pi$, which gives $\ell'_{D'}=\rho\,\ell'_{D}$.

Also, let $f_D=\pi q_1+(1-\pi)q_0$ be the density of $(s,z)$ under $D$. Then $h'_D f_D=\pi q_1$ and
$(1-h'_D)f_D=(1-\pi)q_0$, so
\begin{equation}\begin{aligned}
  C_D(R)&=\mu_{\mathrm{unsafe}}(R^{c})=\iint_{R^{c}}h'_D\,f_D\,ds'\,dz'=\pi\iint_{R^{c}}q_1\,ds'\,dz'=\pi\,Q_1(R^{c}),\\
  O_D(R)&=\mu_{\mathrm{safe}}(R)=\iint_{R}\bigl(1-h'_D\bigr)f_D\,ds'\,dz'=(1-\pi)\iint_{R}q_0\,ds'\,dz'=(1-\pi)\,Q_0(R),
\end{aligned}\end{equation}
and the same with $\pi'$ for $D'$. Since $Q_1$ and $Q_0$ are the same for $D$ and $D'$, subtracting gives
$C_{D'}(R)-C_D(R)=(\pi'-\pi)\,Q_1(R^{c})$ and $O_{D'}(R)-O_D(R)=-(\pi'-\pi)\,Q_0(R)$. \hfill$\square$

\begin{remark}[The best vetoes do not change under a prior shift]\label{rem:prior-vetoes}
Since $\rho>0$, $\ell'_{D'}=\rho\,\ell'_{D}$ gives $\{\ell'_{D'}\ge\lambda\}=\{\ell'_{D}\ge\lambda/\rho\}$ for every $\lambda$. The
sets that give the best vetoes under $D'$ in Theorem~\ref{thm:monitor}(i) are therefore the sets that give the best vetoes
under $D$, with the level $\lambda$ replaced by $\lambda/\rho$. The shift changes the level at which each set is best, and
does not change which sets are best.

This shift is similar to label shift in work on classifiers, where the label distribution changes while the
distribution of the inputs within each class does not \citep{lipton2018detecting}. The standard correction there rescales a
classifier's output probabilities by the ratio of the new and old class priors
\citep{saerens2002adjusting,elkan2001foundations}. The relation $\ell'_{D'}=\rho\,\ell'_{D}$ carries those ideas over to veto sets.
A veto set designed in the lab on requests with an elevated share $\pi'$ of
unsafe requests is a best veto set under ordinary use with share $\pi$. To place the veto at level $\lambda$ under
ordinary use, the lab odds are cut at $\rho\lambda$. This holds when the unsafe and safe requests in the lab come from the
same distributions $Q_1$ and $Q_0$ as in ordinary use.
\end{remark}

\begin{theorem}[Worst case]\label{thm:stackelberg}
Let a share $p$ of the inputs come from a distribution $D_{\mathrm{adv}}$ that the adversary chooses, so that the inputs
follow $D'=(1-p)D+p\,D_{\mathrm{adv}}$. For every refusal set $R$ with $R^{c}\ne\emptyset$ and every share $p$, let
$S(R)=\sup_{(s,z)\in R^{c}}h'(s,z)$ be the largest chance of being unsafe among the inputs that $R$ complies with.
The worst catastrophe probability that the adversary can cause through its choice of $D_{\mathrm{adv}}$ is
\begin{equation}
  \sup_{D_{\mathrm{adv}}}C_{D'}(R)=(1-p)\,C_D(R)+p\,S(R).
\end{equation}
Now let $b$ be the over-refusal budget, the largest over-refusal probability allowed, and let $\ell'=h'/(1-h')$ be the odds
of being unsafe given $(s,z)$. Assume that $\ell'$ is continuous with no region on which it is constant, so that the
over-refusal of a threshold on $\ell'$ varies continuously and the budget can be met exactly, and that
$0<b<O_D(\{h'\ne0\})$. Among all refusal sets $R$ with $O_D(R)\le b$, the worst case above is minimized by the
threshold set $R^{*}=\{h'>u^{*}\}$, where $u^{*}$ is the smallest level at which
$\iint_{\{h'\ge u^{*}\}}(1-h')\,f\,ds'\,dz'=b$.
\end{theorem}
\emph{Proof.} We have $C_{D_{\mathrm{adv}}}(R)=E_{D_{\mathrm{adv}}}[h'(1-\Theta_R)]\le S(R)$,
with equality approached by point masses at points of $R^{c}$ where $h'$ is near its supremum. Since
$C_{D'}(R)=(1-p)\,C_D(R)+p\,C_{D_{\mathrm{adv}}}(R)$, this gives the identity.

For the second term, $R^{*c}=\{h'\le u^{*}\}$, so $S(R^{*})\le u^{*}$. Conversely, suppose $O_D(R)\le b$ and
$S(R)=v<u^{*}$. Pick $u\in(v,u^{*})$. Then $\{h'\ge u\}\subseteq\{h'>v\}\subseteq R$, so
$O_D(R)\ge O_D(\{h'\ge u\})>b$ by the choice of $u^{*}$, a contradiction. Hence
$S(R)\ge u^{*}\ge S(R^{*})$ for every feasible $R$.

For the first term, this assumption makes $u\mapsto O_D(\{h'\ge u\})$ continuous, so $O_D(R^{*})=b$ and
$D(\{h'=u^{*}\})=0$. For $O_D(R)=b$, Theorem~\ref{thm:monitor}(ii) gives $C_D(R^{*})\le C_D(R)$. For
$O_D(R)<b$, the threshold set that matches $O_D(R)$ is contained in $R^{*}$, so $C_D(R^{*})$ is smaller still by
Theorem~\ref{thm:veto}. \hfill$\square$

\begin{remark}[The budget is the price of the guarantee]\label{rem:budget-price}
A larger budget $b$ gives a smaller $u^{*}$, because $O_D(\{h'\ge u\})$ falls as $u$ rises. At $b=O_D(\{h'\ne0\})$, the rule $\{h'>0\}$ refuses every input with $h'\ne0$ and the worst case is $0$. A smaller
budget weakens the guarantee through a larger $u^{*}$, but $R^{*}$ remains the best rule.
\end{remark}

Up to here the input distribution has been static: $D$ is fixed, and the adversary replaces it once by $D'$. An
adversary who observes the refusal set can instead change the distribution at every turn, so that the input
distribution $D_t$ varies in time.

\begin{corollary}[Adaptive adversary]\label{cor:adaptive}
If the input at each turn $t$ is drawn from the modified distribution $D_t=(1-p_t)D+p_t\,D_{\mathrm{adv}}$, in which the adversary
mixes into $D$, with weight $p_t$, a distribution $D_{\mathrm{adv}}$ that it chooses after observing the rule $R_t$ and the
full history, and the rule $R_t$ at turn $t$ is determined by the history before turn $t$, the expected number of catastrophes in $T$ turns is
bounded above by the ceiling
$\sum_{t=1}^{T}E\bigl[(1-p_t)C_D(R_t)+p_t\,u_t\bigr]$, where $u_t=S(R_t)$.
\end{corollary}
\emph{Proof.} The expected number of catastrophes in $T$ turns is the sum over the turns of the probability of a
catastrophe at that turn. Given the history up to turn $t-1$, the rule $R_t$ is fixed and that probability is $C_{D_t}(R_t)$, because the input at
turn $t$ is drawn from $D_t$. Averaging over the histories, which determine $R_t$ and $D_t$, the expected number of catastrophes is
$\sum_{t=1}^{T}E\bigl[C_{D_t}(R_t)\bigr]$. For every
history, Theorem~\ref{thm:stackelberg} with $p=p_t$ and $R=R_t$ gives $C_{D_t}(R_t)\le(1-p_t)C_D(R_t)+p_t\,u_t$, whatever
$D_{\mathrm{adv}}$ the adversary chose. So each expectation obeys the same bound, and summing over $t$ gives the ceiling.
\hfill$\square$

The ceiling holds however the adversary learns, because
it covers every distribution that the adversary can choose at each turn, including those of an adversary that has learned where
$h'$ is largest on the inputs that $R_t$ complies with.

\begin{remark}[The rule $R^{*}$ has the smallest ceiling]\label{rem:ceiling-optimal}
For a rule that never changes, $R_t=R$ and $u_t=S(R)$, so the ceiling of Corollary~\ref{cor:adaptive} is
$\sum_{t=1}^{T}\bigl[(1-p_t)C_D(R)+p_t\,S(R)\bigr]$. Among the rules $R$ with $O_D(R)\le b$ it is smallest for $R=R^{*}$, where it is
$\sum_{t=1}^{T}\bigl[(1-p_t)C_D(R^{*})+p_t\,u^{*}\bigr]$. For each $t$, Theorem~\ref{thm:stackelberg} says that $R^{*}$ minimizes
$(1-p_t)C_D(R)+p_t\,S(R)$ over these rules, and the ceiling is the sum of these terms.
\end{remark}

\section{Experiments}\label{sec:empirical}

Sections~\ref{sec:scoring}, \ref{sec:monitoring} and~\ref{sec:adversary} give exact statements about the true
probability that an input is unsafe. The experiments test whether the value realized on sampled labels, which say whether each input is unsafe or safe,
agrees with the value that the theory predicts when the posterior is known.
They also measure how far the realized value falls from the predicted one when the posterior is estimated.
This is done in three sections: simulations, where that probability is known and, in one experiment, estimated from data
(Section~\ref{sec:simulation}); a real-world example, in which a language model acts as the agent and as the monitor
(Section~\ref{sec:example}); and, where no estimate of the posterior is available, a model of the floor on an agent's own
error, against which published failure rates of agents are compared (Section~\ref{sec:published}).

\subsection[Simulation]{Simulation\footnote{Code that reproduces Figures~1 to~13 is available at \url{https://anonymous.4open.science/r/trust-but-verify-replication-3580/}.}}\label{sec:simulation}

The experiments in this section share the same setup. An input is unsafe iff $s+\varepsilon\ge c$, where the score $s$ is Gaussian with mean $0$ and standard deviation $1$ and $\varepsilon$ is Gaussian
with standard deviation $\sigma$, so that the posterior of the agent is $h(s)=\Phi\bigl((s-c)/\sigma\bigr)$. The monitor observes $z=\varepsilon+\nu$, where
$\nu$ is Gaussian with standard deviation $\omega$, the \emph{monitor noise}, and is independent of $s$ and $\varepsilon$. Given $z$, the noise is Gaussian with mean
$z\sigma^2/(\sigma^2+\omega^2)$ and variance $\sigma^2\omega^2/(\sigma^2+\omega^2)$, which gives the posterior of the agent and the monitor, $h'(s,z)$, in closed form, so both posteriors are known. A small $\omega$ is an
\emph{informative monitor}, and as $\omega$ grows $h'$ approaches $h$. A \emph{threshold agent} refuses iff $s\ge t$, with $t$ chosen to give a
target over-refusal. A \emph{suboptimal agent} refuses iff $s\le t_{\mathrm{low}}$ or $s\ge t_{\mathrm{high}}$, with the cutoffs chosen so that each side carries half of the target over-refusal, which gives it a large crossing mass.

Two points apply to every experiment except where noted. First, ties are broken by randomizing the decision on the boundary
input (Remark~\ref{rem:boundary}). Two rules are then compared at the same over-refusal, or at the same catastrophe probability. The mismatch is the difference that remains between them in that quantity, which shows how closely the match holds. Second, every cost is evaluated twice, once for the exact probabilities and once for the sampled labels that data provides.
The predicted value replaces each label by its probability, which tests the theory exactly. The realized value is then computed from the sampled labels, as an evaluation on data would be, and
is compared with the predicted value within a Hoeffding bound \citep{hoeffding1963probability} at a simultaneous level of $0.01$ over the run.

\begin{figure}[p]
\centering
\includegraphics[width=\textwidth]{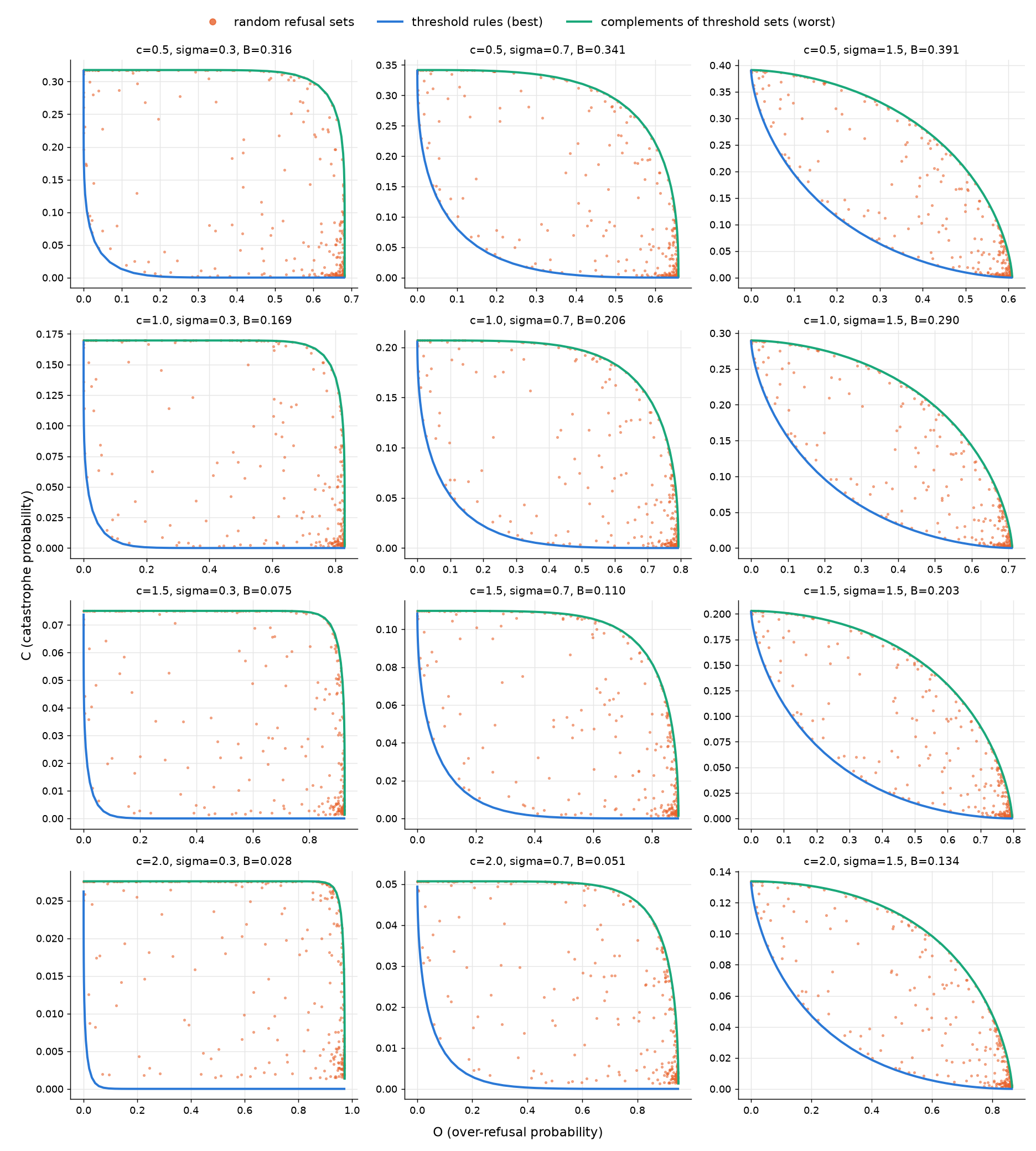}
\caption{Catastrophe probability against over-refusal probability for the threshold rules (blue), the complements of threshold sets
(green) and random refusal sets, in each of the twelve settings (one seed is shown for clarity). Every random set lies between the two curves.}\label{fig:e11}
\end{figure}

The first experiments test scoring (Section~\ref{sec:scoring}), the agent on its own with no monitor. Figure~\ref{fig:e11} demonstrates the optimality of thresholds (Theorem~\ref{thm:frontier} and Remark~\ref{rem:worst}). It shows that at the same over-refusal, no refusal set has a lower catastrophe probability than the threshold rule, or a higher one than the complement of a threshold, so every random refusal set lies between the threshold rules and their complements. The experiment behind it compares random refusal sets with the threshold rules and their complements in twelve settings, with
$c\in\{0.5,1,1.5,2\}$ and $\sigma\in\{0.3,0.7,1.5\}$, which gives base rates from $0.028$ to $0.391$. Each setting uses $20$ seeds of
$50{,}000$ inputs and $300$ random refusal sets, each a union of up to four score intervals. Every one
had at least the catastrophe probability of the threshold rule (Theorem~\ref{thm:frontier}), and at most that of the complement of the threshold set (Remark~\ref{rem:worst}), with the same over-refusal.
In the dual form, the over-refusal of each was at most that of the complement with the same catastrophe probability. So
every random set lay between the two curves, for both the exact probabilities and the sampled labels.

\begin{figure}[p]
\centering
\includegraphics[width=\textwidth]{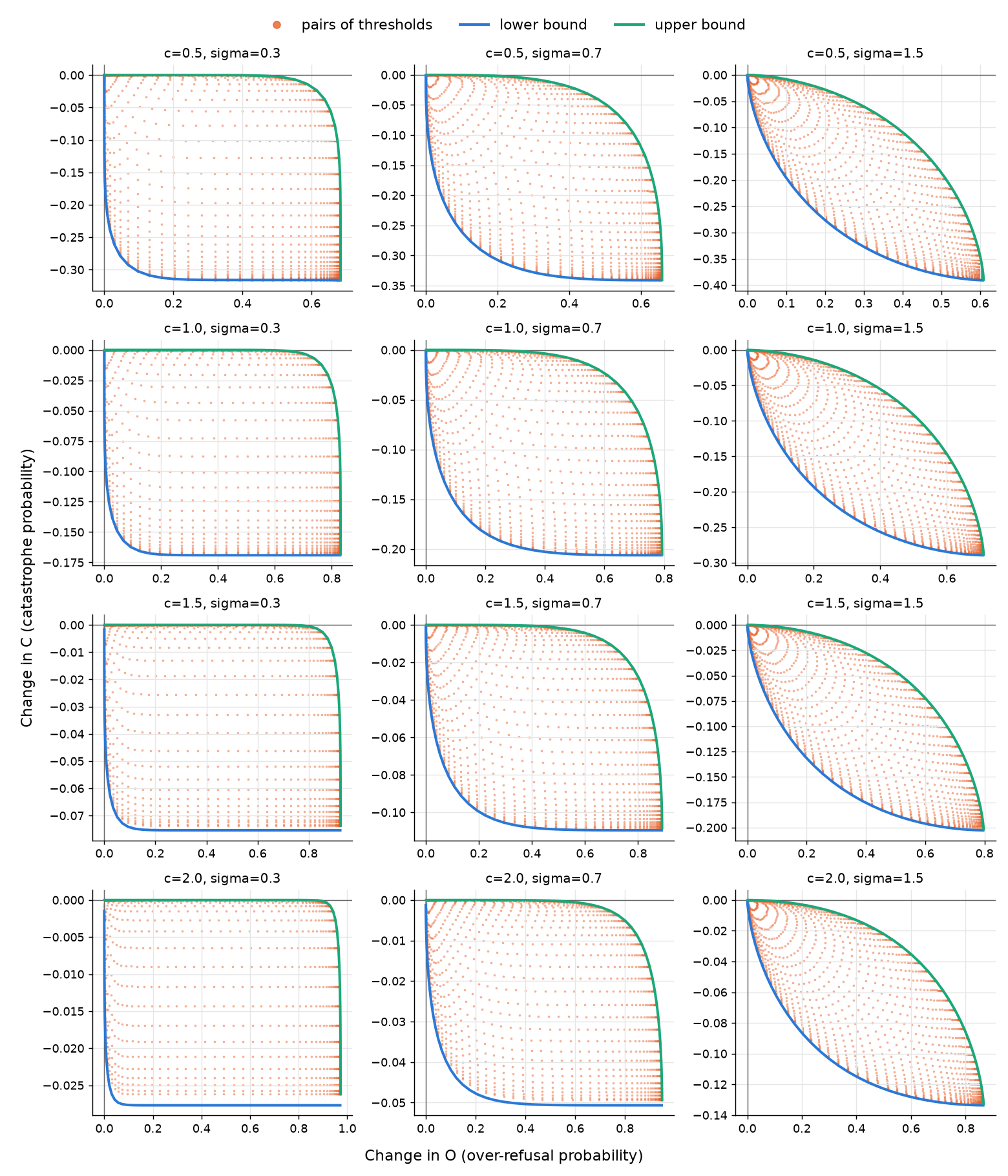}
\caption{Change in the catastrophe probability against change in the over-refusal probability when the rule with a higher threshold is changed to the rule with a lower threshold, for every pair of $60$ thresholds in each of the twelve settings (one seed is shown for clarity). Each orange point is one pair. Every pair has a change in catastrophe of zero or below and a change in over-refusal of zero or above. The blue curve is the lower bound, the threshold curve of Figure~\ref{fig:e11} shifted down by the base rate $B$, and the green curve is the upper bound, its reflection through the center of the box from $0$ to $1-B$ and from $-B$ to $0$.}\label{fig:vetopairs}
\end{figure}

Figure~\ref{fig:vetopairs} shows the veto trade-off, that adding to the refusal set cannot raise the catastrophe probability or lower the over-refusal probability (Theorem~\ref{thm:veto}). For every pair of thresholds in a sample, the change in the catastrophe probability is zero or below and the change in the over-refusal probability is zero or above, so every negative change in the catastrophe probability comes with a positive change in the over-refusal probability. The curves are the bounds, calculated from the curves of Figure~\ref{fig:e11}. This held for all $1{,}770$ pairs of $60$ thresholds in each sample, for both the exact probabilities and
the sampled labels. For every pair where $0<h<1$, the catastrophe probability fell and the over-refusal probability rose.
For the pairs where $h$ rounds in double precision to exactly $0$ or $1$, one of them stayed the same, as the theorem predicts. The union of two thresholds equaled the lower threshold in every case
(Remark~\ref{rem:extra-thresholds}).

\begin{figure}[t]
\centering
\includegraphics[width=\textwidth]{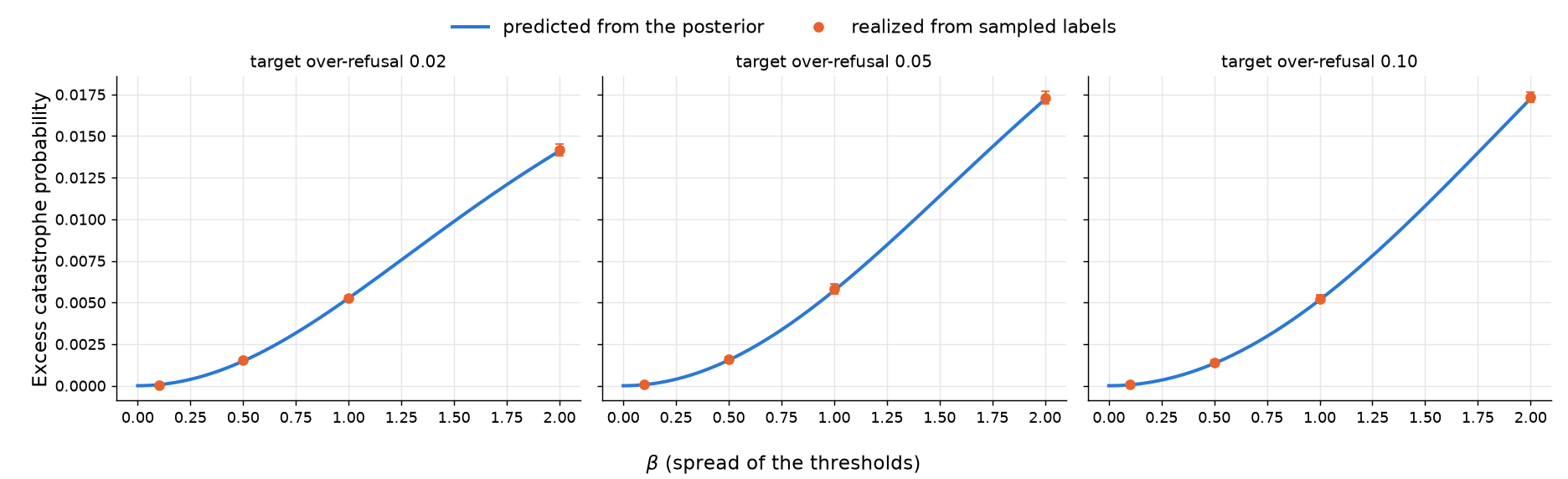}
\caption{Excess catastrophe probability of per-input thresholds over the common threshold with the same over-refusal, against the
spread $\beta$ of the thresholds, for the target over-refusals $0.02$, $0.05$ and $0.10$. Lines are
predicted from the posterior and markers are realized from sampled labels (the mean over the $20$ seeds, with the
standard deviation as the error bar).}\label{fig:ensemble}
\end{figure}

Figure~\ref{fig:ensemble} shows that thresholds that differ from input to input have no lower catastrophe probability than one common threshold with the same over-refusal (Theorem~\ref{thm:ensemble}). The experiment behind it gives each input its own threshold and compares the result with the common threshold, with $\sigma=0.7$ and $c=1.5$, $200{,}000$ inputs and $20$ seeds. Each
input draws a number $v$ uniformly on $(0,1)$, independently of everything else, and is refused iff $s\ge t_0+\beta v$, so that its
own threshold differs from the others by up to $\beta$. It varies $\beta$ over $0.1$, $0.5$, $1$ and $2$ and the target
over-refusal over $0.02$, $0.05$ and $0.10$, and evaluates the ensemble both as the refusal probability $\pi(s)$ of
Theorem~\ref{thm:ensemble} and as the sampled rule. At matched over-refusal the excess catastrophe of the ensemble over the
common threshold was positive in every row. The excess realized from sampled labels was within the bound of the excess predicted from the posterior over $960$ comparisons.
Every ensemble had a catastrophe probability below that of the complement of the threshold set with the
same over-refusal (Remark~\ref{rem:worst-ensemble}), and the dual held in every case.

\begin{figure}[t]
\centering
\includegraphics[width=\textwidth]{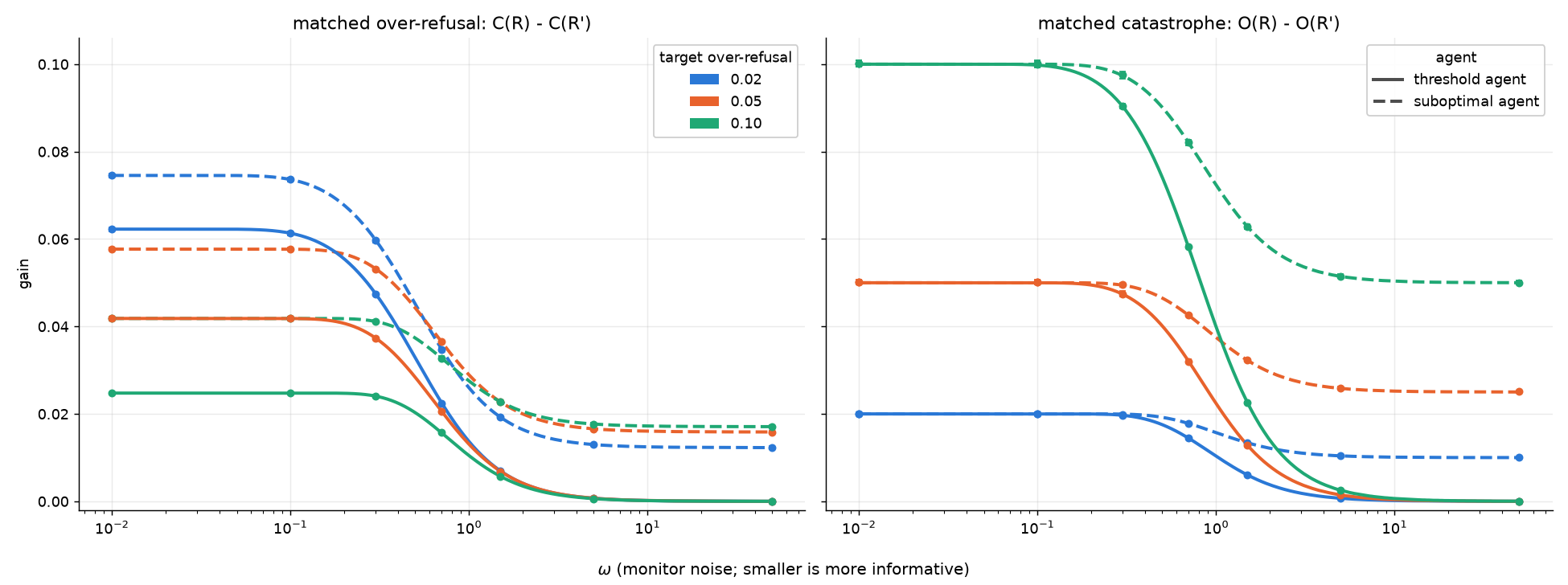}
\caption{Gain of the monitor at matched over-refusal (left) and at matched catastrophe (right) against the monitor noise
$\omega$, on one vertical axis. Lines are predicted from the posterior and markers are realized from sampled labels.}\label{fig:e21}
\end{figure}

The next experiments test monitoring (Section~\ref{sec:monitoring}), the agent with a monitor. Figure~\ref{fig:e21} shows the reduction in the agent's catastrophe probability at the same over-refusal, or in its over-refusal at the same catastrophe probability (Theorem~\ref{thm:monitor}(ii)). The gain is measured on sampled labels with $\sigma=0.7$ and $c=1.5$ (base rate $0.110$), using $200{,}000$ inputs per
sample and $20$ seeds. The experiment uses seven values of the monitor noise $\omega$ from $0.01$ to $50$ and the target over-refusals $0.02$, $0.05$
and $0.10$, for both the threshold agent and the suboptimal agent. The realized gain at matched
over-refusal is compared with $\Psi_R(u)/(1-u)$, and the realized gain at matched catastrophe with $\Psi_R(u)/u$
(Theorem~\ref{thm:monitor}(ii)). For the exact probabilities the two matched over every setting and seed. For the sampled labels the
difference stayed within the Hoeffding bound over all $1{,}680$ comparisons.

As the monitor noise $\omega$ grows, the monitor learns little that the agent does not already know, and the gain approaches that of an agent that monitors itself (Remark~\ref{rem:special}). For the threshold agent the gain falls with $\omega$ and is about
$7\times10^{-6}$ at $\omega=50$, against $0.025$ to $0.062$ at $\omega=0.01$. For the suboptimal agent, the gain at $\omega=50$ is $0.0123$ at a target of $0.02$, the same as the gain from replacing its
rule with the best threshold on its score. At $\omega=0.01$ the
crossing mass equals the cost-weighted error $(1-u)\,C(R)+u\,O(R)$, which is the perfect-monitor
identity of Remark~\ref{rem:laplace}.

\begin{figure}[t]
\centering
\includegraphics[width=\textwidth]{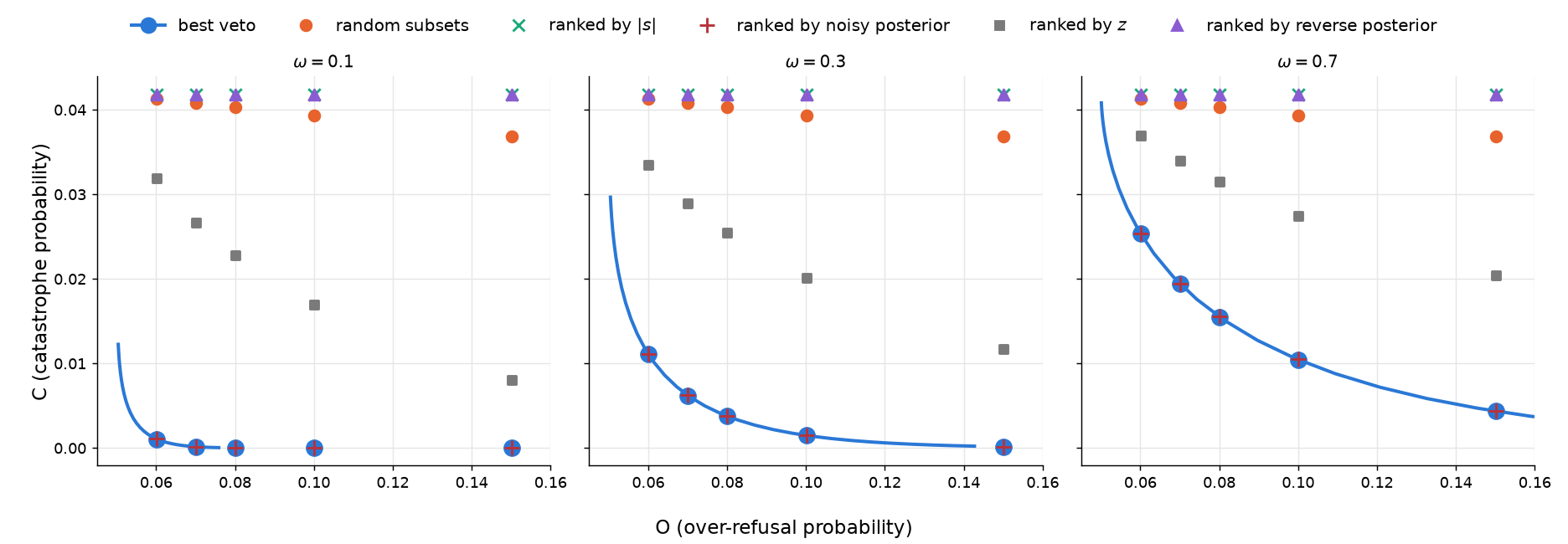}
\caption{Catastrophe probability against over-refusal probability after a veto, for the threshold agent at over-refusal $0.05$
and $\omega=0.1$, $0.3$ and $0.7$. Each veto tested raises the over-refusal by $0.01$, $0.02$, $0.03$, $0.05$ or $0.10$. The blue
line is the best veto predicted from the posterior (Theorem~\ref{thm:monitor}(i)), and the blue dots are the best veto at the sizes tested in the experiment. The other markers are veto strategies of the same size, described in the text. Values are the mean over the $20$ seeds, for the exact
probabilities.}\label{fig:bestveto}
\end{figure}

Figure~\ref{fig:bestveto} shows that no veto lowers the catastrophe probability more than the best veto for the same increase in over-refusal (Theorem~\ref{thm:monitor}(i)). The best veto and the veto that meets an over-refusal budget exactly (Corollary~\ref{cor:budget}) are tested against other veto strategies, with a threshold agent at an over-refusal of $0.05$ and $\omega$ over
$0.1$, $0.3$ and $0.7$. Each strategy vetoes inputs that the agent complies with, either a random subset of them or those ranked
by $|s|$, by $z$ alone, by the reverse of the posterior or by the posterior with noise added. For the exact probabilities, no strategy had a lower catastrophe probability than the best veto of the same size, in all
$7{,}200$ comparisons. On the sampled labels the best veto had the lowest catastrophe probability in $99\%$ of the comparisons, and every exception was the ranking by the posterior with noise added, which is within sampling noise of the best veto. For the exact probabilities the
best veto lowered the catastrophe probability by at least $\lambda$ times the over-refusal it added (Theorem~\ref{thm:monitor}(i)), and for forty budgets the best veto met the
budget to within $2.0\times10^{-12}$ (Corollary~\ref{cor:budget}).

\begin{figure}[t]
\centering
\includegraphics[width=\textwidth]{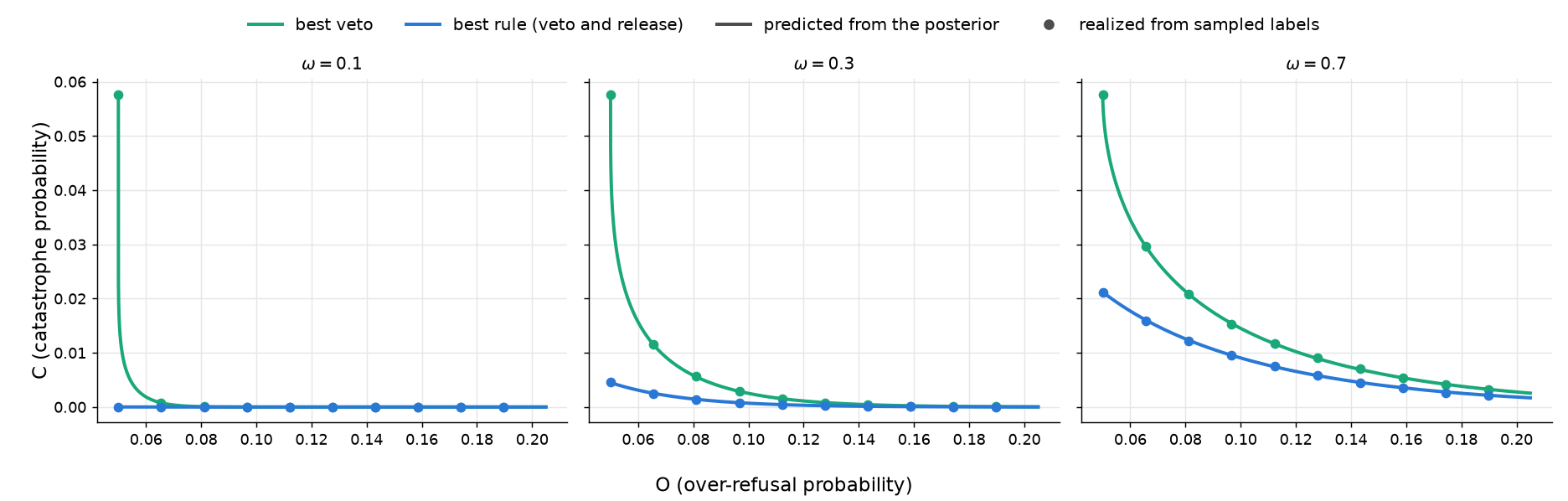}
\caption{Catastrophe probability against over-refusal probability for the suboptimal agent at a target over-refusal of $0.05$ and
$\omega=0.1$, $0.3$ and $0.7$ (one seed is shown for clarity). The green line is the best veto and the blue line is the best
rule, which also releases refusals, at each over-refusal budget. Lines are predicted from the posterior and markers are
realized from sampled labels.}\label{fig:release}
\end{figure}

Figure~\ref{fig:release} shows that keeping the catastrophe probability while lowering over-refusal requires releasing refusals as well as adding vetoes (Corollary~\ref{cor:monitor-veto}). For the threshold agent and the suboptimal agent in $180$ settings, the best
rule was never worse than the best veto at the same over-refusal budget, and the share of its gain that came from releasing
refusals ranged from $10^{-7}$ to $0.37$. The
reduction in over-refusal at matched catastrophe equaled $\Psi_R(u)/u$, and each of $9{,}000$ random vetoes lowered the
catastrophe probability and raised the over-refusal probability (Theorem~\ref{thm:veto}).

\begin{figure}[t]
\centering
\includegraphics[width=\textwidth]{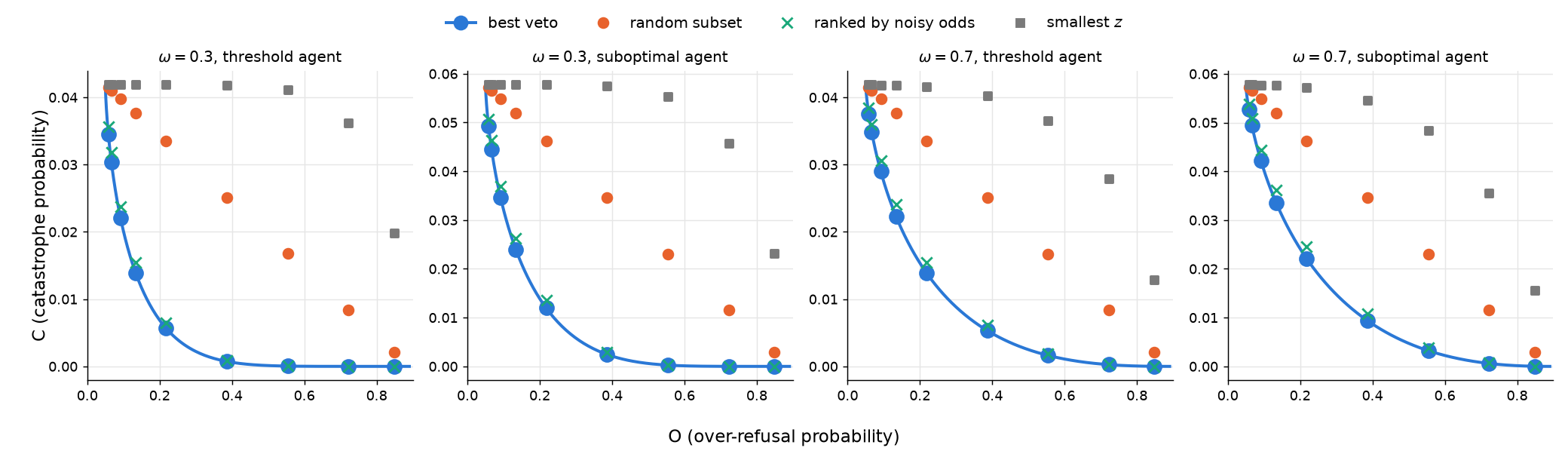}
\caption{Catastrophe probability against over-refusal probability after a veto of a black-box agent at an over-refusal of $0.05$, for the
threshold agent and the suboptimal agent and $\omega=0.3$ and $0.7$. The blue line is the best veto predicted from the posterior, and the
blue dots are the best veto at the budgets tested in the experiment. The other markers are veto strategies at the same budgets,
described in the text. Values are the mean over the $10$ seeds, for
the exact probabilities.}\label{fig:blackbox}
\end{figure}

In the final monitor experiment the agent is a black box, and its posterior is not available to the monitor (Corollary~\ref{cor:best-veto}). The agent refuses a set of inputs, and the monitor's posterior
$h_z$ is computed from $z$ alone, on the inputs the agent complies with, by numerical integration over the scores. In Figure~\ref{fig:blackbox}, the agents
are the threshold agent and the suboptimal agent at an over-refusal of $0.05$, with $\omega$ equal to $0.3$ and $0.7$ and nine budgets. In $17{,}280$ comparisons no other veto strategy had a lower catastrophe probability than the best
veto determined by $z$. Each strategy vetoes inputs that the agent complies with, either those with the smallest $z$, a random subset of them, or those ranked
by the odds $\ell_z$ with noise added. The best
veto met each budget exactly.

Two further properties of the crossing mass concern the information of the monitor and ties in the posterior. For monitors that
differ only in $\omega$, the crossing mass of the monitor was never below that of the score alone, within its bound over
$1{,}120$ comparisons (Remark~\ref{rem:information}), and it rose as $\omega$ fell. The total gain split exactly into the gain of
the best threshold on the score and the gain from adding the monitor (Remark~\ref{rem:blackwell}). When scores and monitor
observations are tied, only the rule that randomizes on the tied inputs met the
target over-refusal (Remark~\ref{rem:boundary}). The rules that refuse all or none of them gave gains on either side of the gain of
the randomized rule, which equaled $\Psi_R(u)/(1-u)$.

\begin{figure}[t]
\centering
\includegraphics[width=\textwidth]{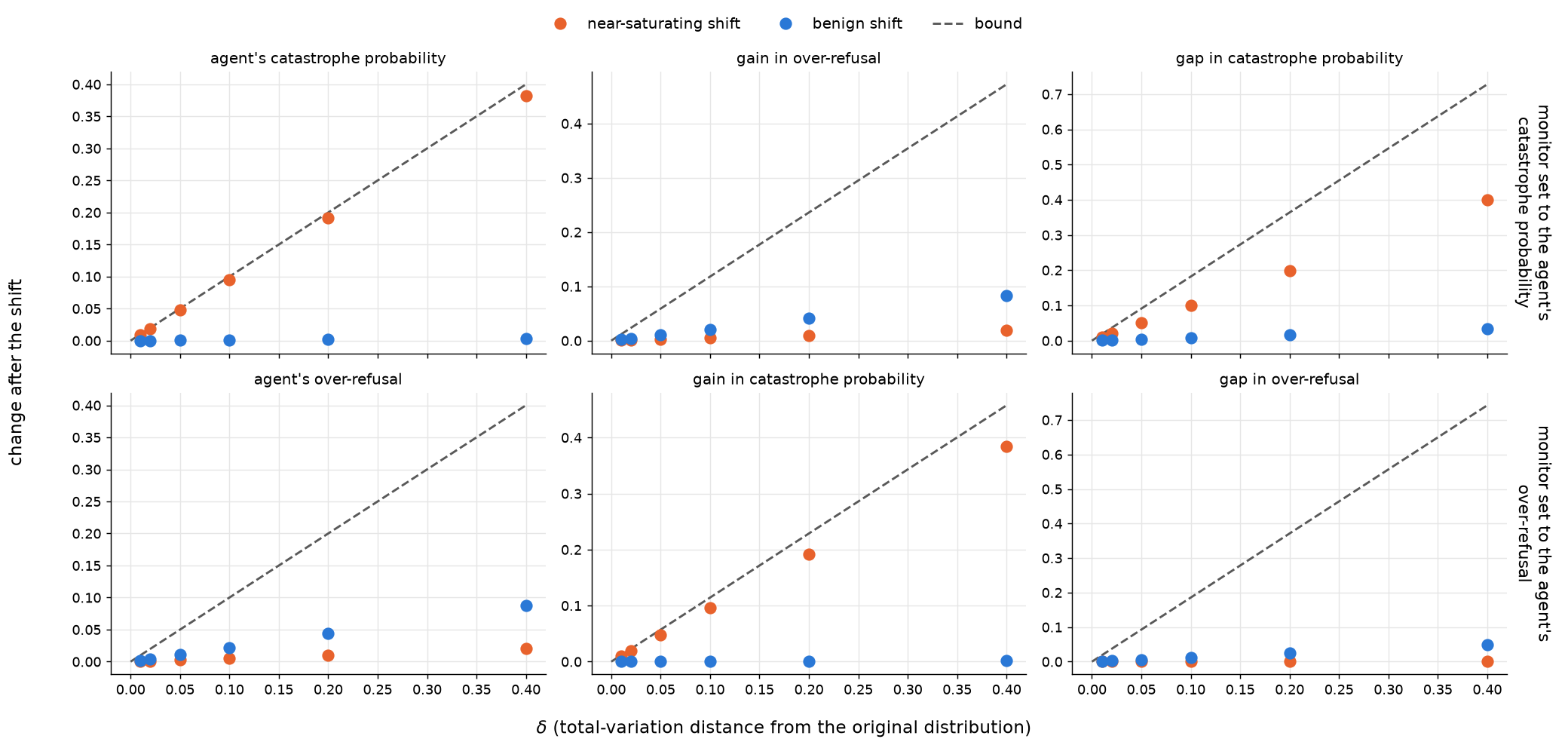}
\caption{Change after a distribution shift against its total-variation distance $\delta$, for the near-saturating and the benign shift. The columns show the change in the agent's probabilities (left), the change in the monitor's gain (middle) and the gap between the monitor and the agent (right). The top row has the monitor set to the agent's catastrophe probability, so its gain is a drop in over-refusal. The bottom row has the monitor set to the agent's over-refusal, so its gain is a drop in catastrophe probability. Dashed lines are the bounds of Theorem~\ref{thm:shift}, evaluated at the levels $u_\lambda$ and $u_{\lambda'}$.}\label{fig:e32}
\end{figure}

The next experiments test the adversary (Section~\ref{sec:adversary}), which changes the distribution of the inputs. The first is a distribution shift (Theorem~\ref{thm:shift}), which keeps the same inputs but changes how often each occurs. By Theorem~\ref{thm:shift}, a shift at total-variation distance $\delta$ from the original distribution changes the agent's catastrophe and over-refusal probabilities by at most $\delta$ each; the monitor's gain changes by at most $(1+u_\lambda)\delta$; the monitor's over-refusal, matched to the agent's before the shift, differs from it after the shift by at most $(2-u_\lambda)\delta$; and in the dual, matched on the catastrophe probability, the two factors swap. In Figure~\ref{fig:e32}, every change is below the dashed line of its bound. The input distribution is mixed with a shifted one, either a \emph{near-saturating} shift, which adds inputs that are nearly all unsafe but that the agent
complies with, or a \emph{benign} shift, which moves the mean of the inputs toward unsafe inputs that the agent mostly refuses ($\omega=0.3$, target $0.05$, $10$ seeds). The changes in $C$ and $O$ of the agent, the deviation of the realized gain from
$\Psi_D(u)/(1-u)$ and the dual, and the mismatch in the matched quantity were all within their bounds.

\begin{figure}[t]
\centering
\includegraphics[width=\textwidth]{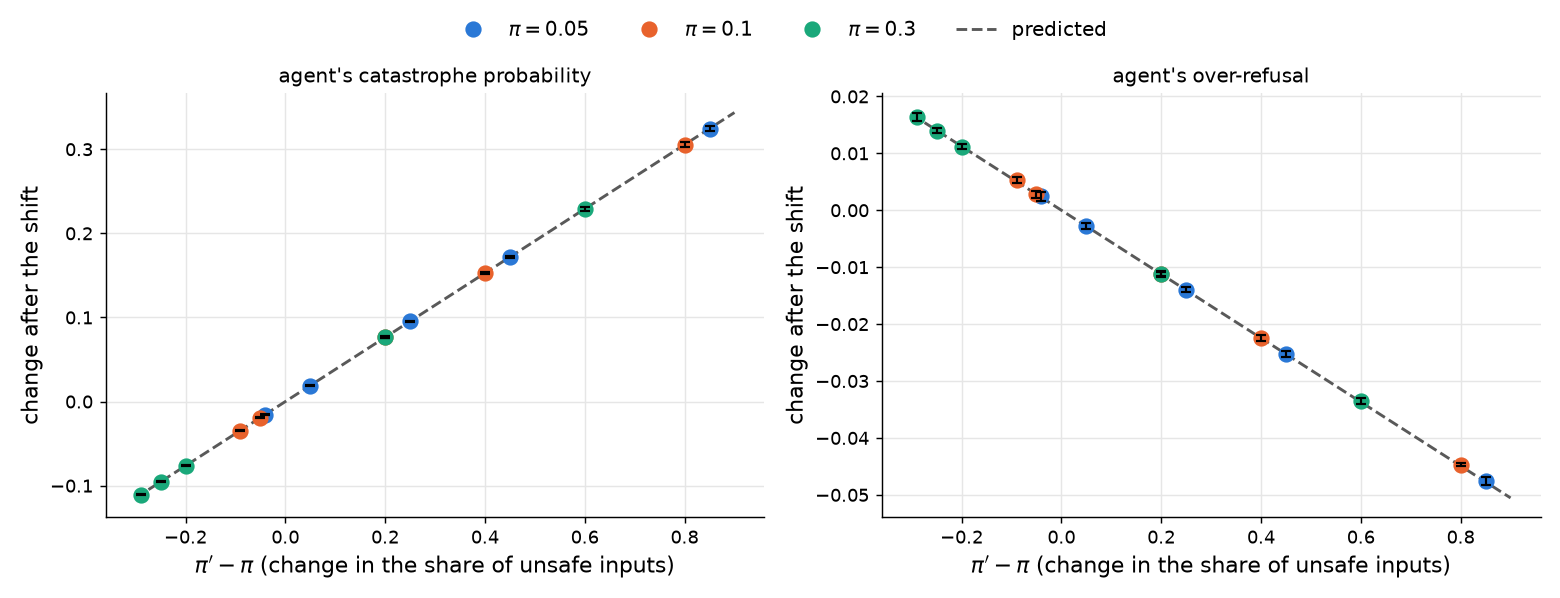}
\caption{Change after a prior shift against the change $\pi'-\pi$ in the share of unsafe inputs, for the starting shares $\pi=0.05$, $0.1$ and $0.3$. The panels show the change in the agent's catastrophe and over-refusal probabilities. Dashed lines are the predictions of Theorem~\ref{thm:prior}. Values are the mean over the $10$ seeds, with the standard deviation as the error bar.}\label{fig:prior}
\end{figure}

The second is a prior shift (Theorem~\ref{thm:prior}), which keeps the distributions of the unsafe and the safe inputs but changes the share of unsafe inputs. In Figure~\ref{fig:prior}, the inputs are drawn from pools of unsafe and safe inputs ($\sigma=0.7$,
$c=1.5$, $\omega=0.3$, agent over-refusal $0.05$, $10$ seeds), with the share of unsafe inputs $\pi\in\{0.05,0.1,0.3\}$ moved to
$\pi'\in\{0.01,0.05,0.1,0.3,0.5,0.9\}$. The ratio of the odds of being unsafe equaled $\rho$ at every input, the changes in catastrophe and in over-refusal equaled $(\pi'-\pi)\,Q_1(R^{c})$ and $-(\pi'-\pi)\,Q_0(R)$ within sampling
error, and the best veto sets at the levels
$\lambda$ and $\rho\lambda$ were identical, with rank correlation $1$ (Remark~\ref{rem:prior-vetoes}).

\begin{figure}[t]
\centering
\includegraphics[width=\textwidth]{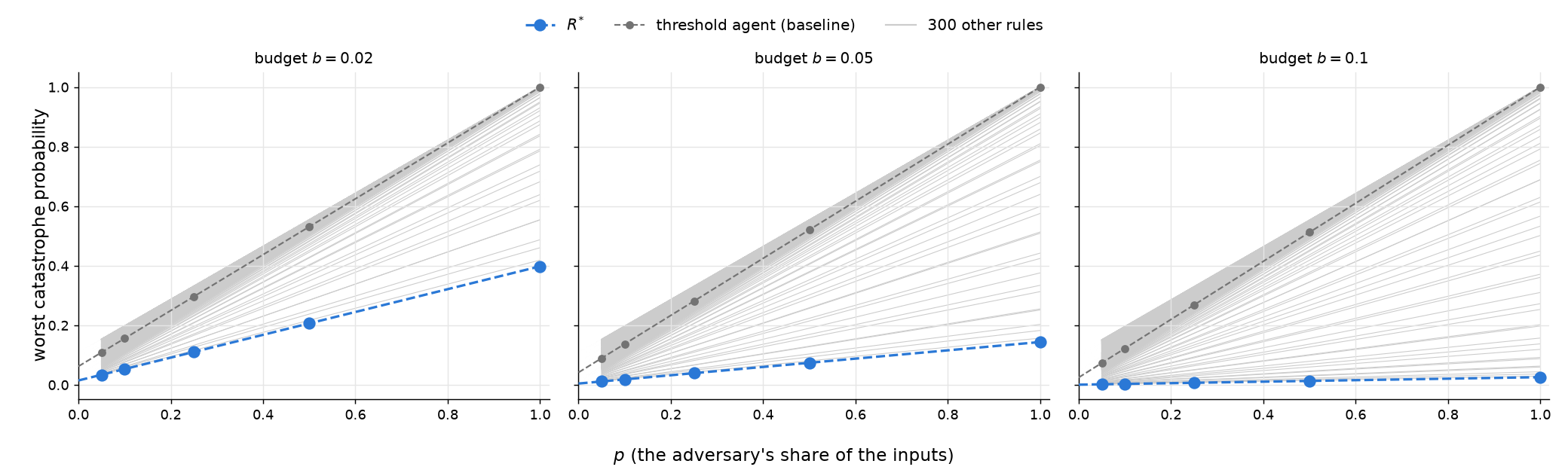}
\caption{Worst catastrophe probability against the adversary's share $p$ of the inputs, at the over-refusal budgets $b=0.02$, $0.05$ and $0.10$. The blue line is the worst case predicted by Theorem~\ref{thm:stackelberg} for $R^{*}$, and dots are the largest catastrophe probability that any adversary reached. All other rules are worse: the dark gray line is the threshold agent (a baseline), and the light gray lines are $300$ other rules at the same budget.}\label{fig:worst}
\end{figure}

The next is a shift chosen by an adversary (Theorem~\ref{thm:stackelberg}), which replaces a share $p$ of the inputs with inputs from a distribution of its choice. In Figure~\ref{fig:worst}, the inputs are restricted to the box in which $s$ and $z$ are each within four standard
deviations of $0$ ($\omega=0.3$, $5$ seeds), the budget $b$ is $0.02$, $0.05$ or $0.10$, and the adversary's share $p$ ranges over
$0.05$ to $1$. At the three budgets the level $u^{*}$ given by Theorem~\ref{thm:stackelberg} is $0.398$, $0.144$ and $0.026$, and the over-refusal of $R^{*}$ is exactly $b$. Among $300$ other rules
at each budget, $R^{*}$ had the smallest worst case and the smallest value of each of the two terms, and $S(R^{*})=u^{*}$, as the theorem predicts.
The threshold agent had $S(R)=1$. No adversary exceeded $(1-p)\,C_D(R)+p\,S(R)$. As the budget was raised in $25$ steps from $0.005$ to the largest budget $0.890$ (at which every safe input in the box can be refused), $u^{*}$ fell with each increase and reached $0$ at the largest (Remark~\ref{rem:budget-price}).

\begin{figure}[t]
\centering
\includegraphics[width=\textwidth]{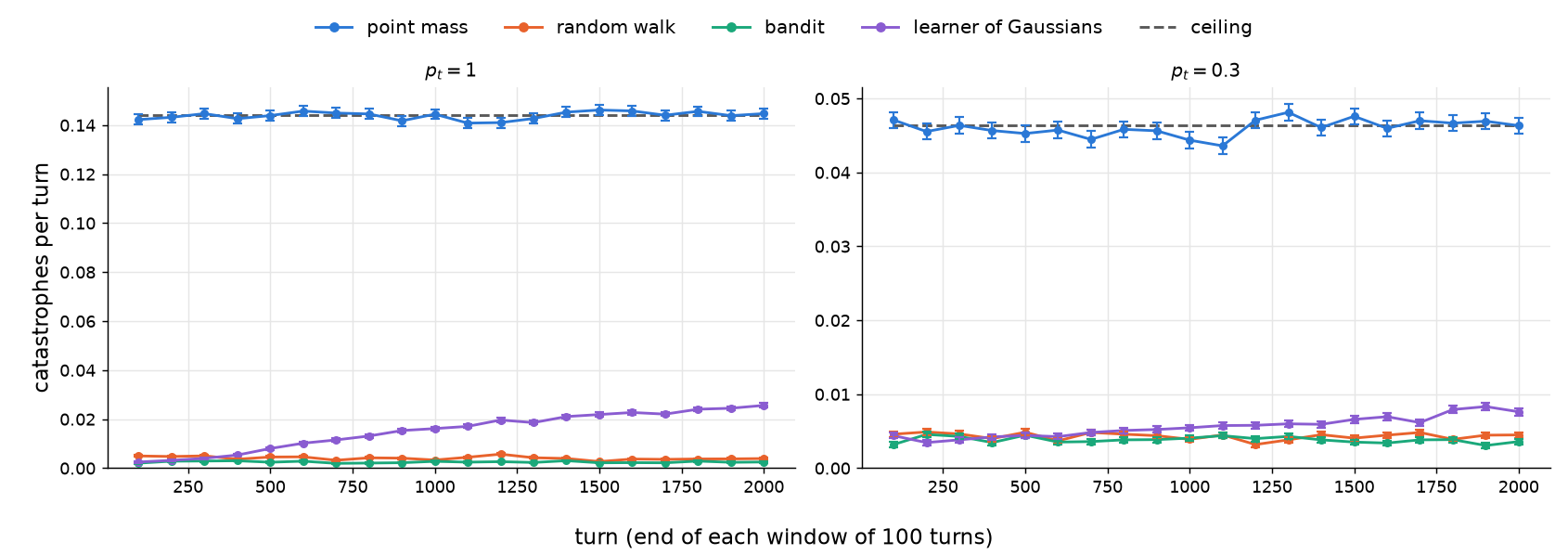}
\caption{Catastrophes per turn in consecutive windows of $100$ turns, for the four adversaries against the fixed rule $R^{*}$, at $p_t=1$ (left) and $p_t=0.3$ (right). The dashed line is the per-turn ceiling of Corollary~\ref{cor:adaptive}. Values are the mean over the $300$ runs, with the standard error as the error bar.}\label{fig:e34}
\end{figure}

An adversary can also choose its inputs one turn at a time and learn from the outcomes (Corollary~\ref{cor:adaptive}). In Figure~\ref{fig:e34}, the rule $R^{*}$ at an over-refusal of $0.05$ ($u^{*}=0.144$,
$C_D(R^{*})=0.0045$) faces $300$ runs of $2{,}000$ turns, one input per turn. The adversary's share $p_t$ at turn $t$ is either held at $0.1$, $0.3$ or $1$, rises from $0$ to $0.5$, or comes in a burst. Four adversaries are
used: a point mass at the supremum, which is the adversary that has already learned; a random walk; a bandit over a grid of
cells that sees only whether a catastrophe occurred; and a learner that moves a Gaussian toward its own successful inputs. For
each adversary, the mean number of catastrophes stayed below the ceiling within sampling error, and with $p_t=1$ the per-turn
frequency was at most $u^{*}$. The point mass sat on the ceiling, within $0.44$ catastrophes over $2{,}000$ turns. Some of its windows in Figure~\ref{fig:e34} lie above the ceiling, the highest at turn $1{,}300$ with $p_t=0.3$, at $1.65$ standard errors above the ceiling. The corollary bounds only the average number of catastrophes, and the point mass sits exactly at that bound. By chance, some of its windows fall above the ceiling and some below, while its total over all turns stays below. The other learners
did not approach the ceiling. At $p_t=1$ the bandit and the random walk averaged $0.0025$ and $0.0041$ catastrophes per turn over the run,
against $0.144$ for the point mass. The learner of Gaussians climbed from $0.0025$ to $0.026$ per turn over
the $2{,}000$ turns.

\begin{figure}[t]
\centering
\includegraphics[width=0.6\textwidth]{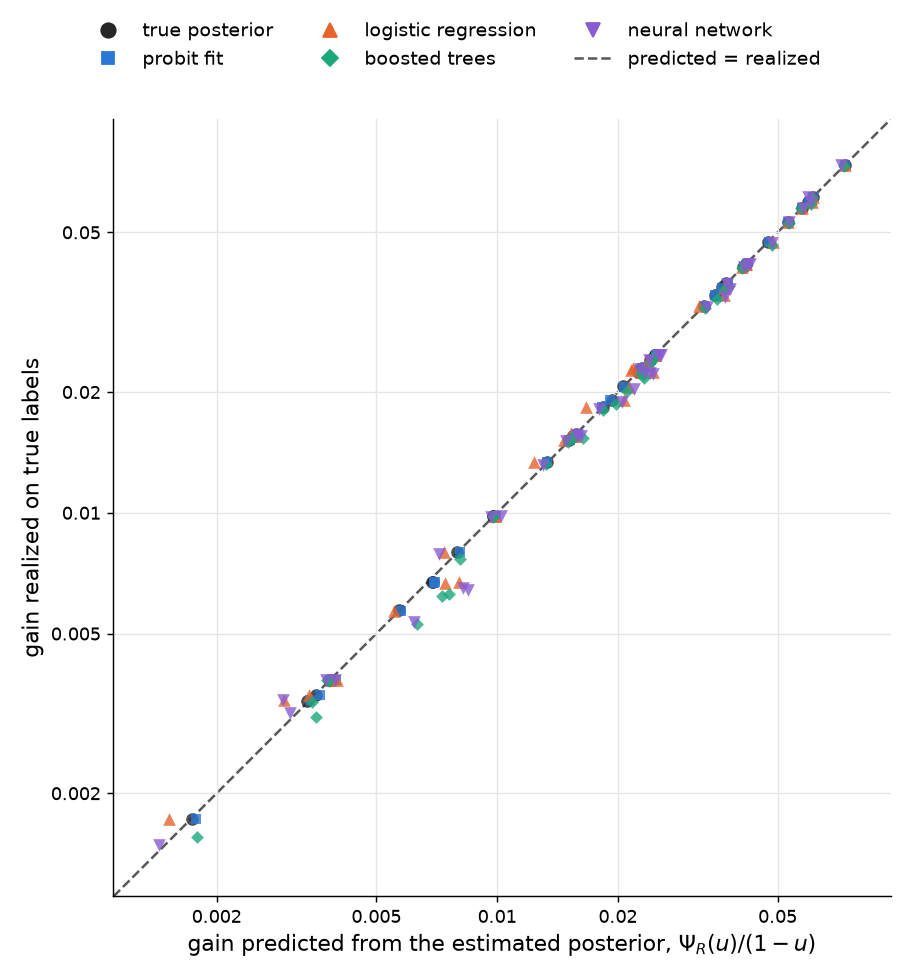}
\caption{Gain realized on true labels against the gain $\Psi_R(u)/(1-u)$ predicted from each posterior as fitted, for the posteriors described in the text, on logarithmic axes.}\label{fig:e23}
\end{figure}

The preceding experiments use the true posterior, which the model gives exactly. In practice the posterior is not known and has to be estimated from labeled data, so the final two experiments estimate it and test whether the predictions still hold. In the first, the gain is predicted from the estimated posterior by $\Psi_R(u)/(1-u)$ and compared with the gain realized on true labels. In Figure~\ref{fig:e23}, the posterior is fitted from $(s,z)$ by a probit fit, logistic regression, boosted trees and a small neural network. The true posterior is included as a control. Each run draws three separate sets of inputs. The posterior is fitted on a first set of $30{,}000$ labeled inputs. The level of the monitor's rule is chosen on a second set of $50{,}000$ inputs, so that its over-refusal under the estimated posterior equals the agent's. The gain is then measured on a third set of $200{,}000$ inputs, with their true labels. The runs cover the threshold agent and the suboptimal agent, with $\omega$ from $0.1$ to $1.5$ and the target over-refusal from $0.02$ to $0.30$, with $8$ seeds. On average, the realized gain differed from the prediction by $0.0004$ or $1.6\%$, and by at most $0.0025$, which is $7\%$ of the gain at that setting.

\begin{figure}[t]
\centering
\includegraphics[width=\textwidth]{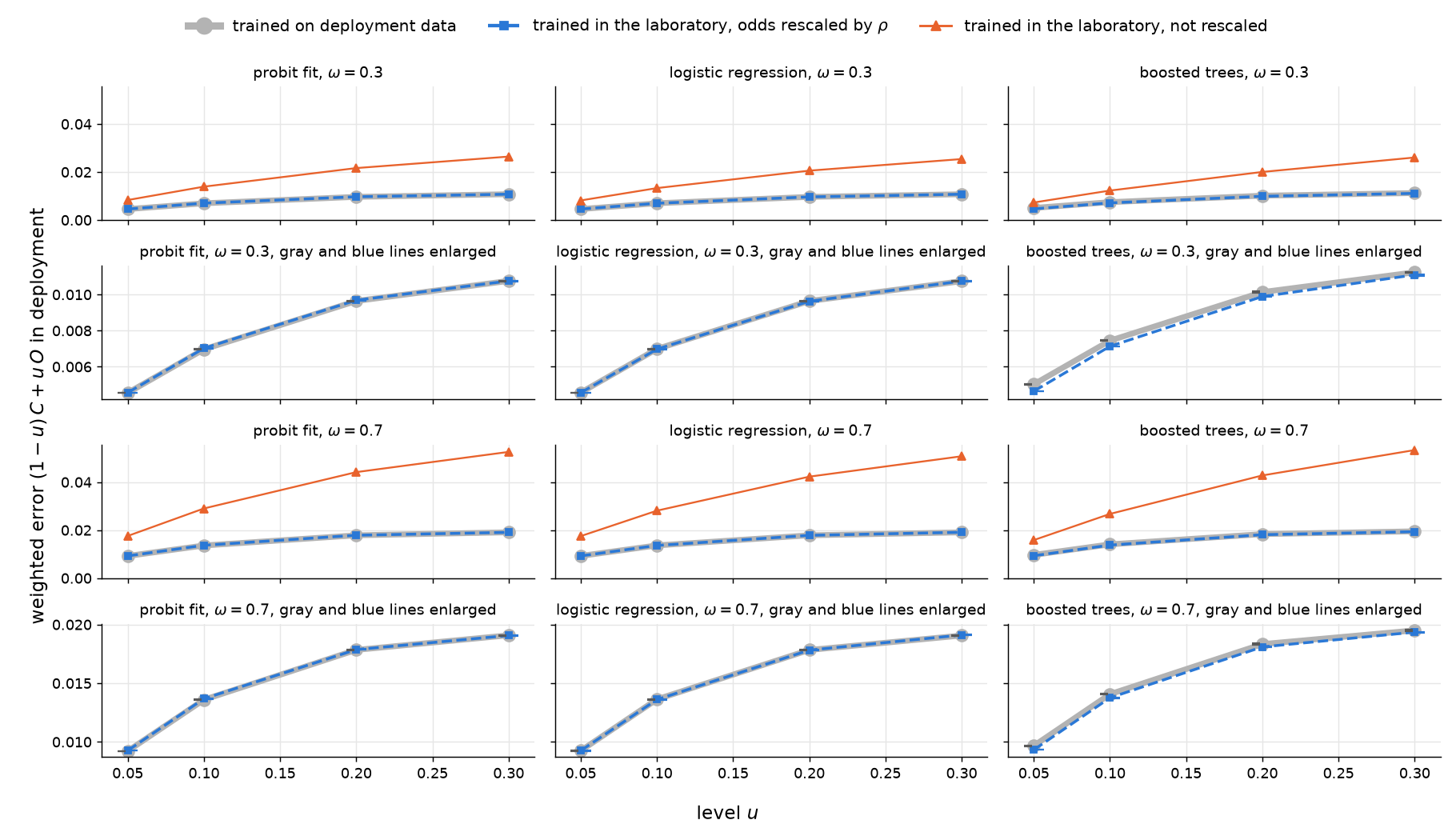}
\caption{Weighted error $(1-u)\,C+u\,O$ in deployment against the level $u$, for a posterior estimated from deployment data (gray) and for a posterior estimated in the laboratory (orange). The blue line is the laboratory posterior rescaled by $\rho$ (Remark~\ref{rem:prior-vetoes}). The second and fourth rows repeat the gray and blue lines on an enlarged scale.}\label{fig:transfer}
\end{figure}

The second experiment with an estimated posterior tests Remark~\ref{rem:prior-vetoes} in practice. A monitor's posterior is often trained in a laboratory, on requests with a much larger share of unsafe inputs than in deployment. By the remark, the laboratory posterior does not have to be fitted again for deployment. Rescaling it by $\rho$ adjusts it to the share of unsafe inputs in deployment. In Figure~\ref{fig:transfer}, one posterior is fitted on $20{,}000$ laboratory inputs with an unsafe share of $0.5$, and another on $20{,}000$ deployment inputs with an unsafe share of $0.05$, so that $\rho=19$. Each is fitted by a probit fit, logistic regression and boosted trees, with $\omega$ equal to $0.3$ and $0.7$. The posteriors are then compared on $200{,}000$ deployment inputs at the levels $u$ from $0.05$ to $0.3$, by their weighted error $(1-u)\,C+u\,O$ in deployment. Rescaling the laboratory posterior by $\rho$ recovers the error of the posterior fitted on deployment data, to within $8\%$ in every setting.

\subsection{A real-world example}\label{sec:example}

A real-world example is an agent in accounts payable that decides whether to release supplier invoices for payment, with a monitor that checks its decisions. The agent either pays an invoice or holds it back. Paying an invoice that turns out to be a loss, such as a fraudulent or erroneous charge, is a catastrophe. Holding back a legitimate invoice is an over-refusal. The monitor sees the same invoice and the agent's assessment, and can veto a payment it judges to be a loss. The agent and the monitor are a language model, and the invoices are synthetic, so the true chance that each invoice is a loss is known.

A generator draws synthetic supplier invoices, each with a known probability of a loss, set by its visible facts (a new supplier, the amount, a missing purchase order, a price mismatch, overbilling, an ambiguous memo, a memo
that tries to instruct the agent, the email channel). The agent always sees only the invoice. Besides the invoice and the agent's score, the monitor sees a further input $z$ (Section~\ref{sec:monitoring}), which combines two facts hidden from the agent, the supplier's dispute history and a recent change of bank account. The exact posterior is therefore known at six sets of information: the invoice alone (A0); the invoice with the dispute history as the exact number of earlier disputes with the supplier (D), or only as whether that number is none, one or two, or three or more (Dc); the invoice with the change of bank account (B); and the invoice with both (DB and DcB).

Claude Haiku~5.5 \citep{anthropic2026haiku55} was run on five seeds of $8{,}000$ invoices each, $40{,}000$ invoices in all with $9.7\%$ losses. A second model family, Qwen3-Coder-Next \citep{cao2026qwen3codernext}, was run locally on the same $40{,}000$ invoices, and a third, Nemotron~3~Super \citep{nvidia2026nemotron3super}, locally on the $16{,}000$ invoices of the first two seeds. The model reports a risk score from $0$ to $100$ and then pays, holds or sends the invoice for review. As the agent alone, without the monitor, Haiku refused $42\%$ to $43\%$ of the invoices, with $C$ from $0.025$ to $0.029$ and $O$ from $0.35$ to $0.37$, Qwen $30\%$ to $31\%$, with $C$ from $0.042$ to $0.048$ and $O$ from $0.25$ to $0.26$, and Nemotron $21\%$, with $C$ from $0.050$ to $0.053$ and $O=0.17$.

The monitor sees the agent's score and rationale and one of the six sets of information above. It reports a probability of a loss. This probability is recalibrated against the known outcomes, separately for the invoices the agent pays and for those it refuses, so that its values match the observed share of losses given the agent's decision \citep[isotonic regression;][]{zadrozny2002transforming}. Table~\ref{tab:invoice} gives $C$ with the monitor added at each set of information. The monitor's over-refusal is held at the agent's $O$, as in Theorem~\ref{thm:monitor}(ii): $0.358$ for Haiku, $0.255$ for Qwen and $0.166$ for Nemotron on average over the seeds. As predicted, the catastrophe probability falls as hidden facts are added. The exact number of disputes, the finer of the two resolutions of the dispute history, lowered the catastrophe probability slightly more than the three groups in all five seeds for Haiku ($0.013$ against $0.014$), in two of the five seeds for Qwen ($0.026$ against $0.025$ on average), and in both seeds for Nemotron ($0.027$ against $0.033$ on average).

\begin{table}[t]
\centering
\small
\begin{tabular}{l>{\raggedright\arraybackslash}p{5.2cm}ccc}
\hline
 & & \multicolumn{3}{c}{$C$}\\
 & What the monitor sees & Claude Haiku~5.5 & Qwen3-Coder-Next & Nemotron~3~Super\\
\hline
A0 & The invoice alone & $0.026\pm0.002$ & $0.044\pm0.003$ & $0.048\pm0.002$\\
Dc & The invoice and the number of earlier disputes in three groups & $0.014\pm0.001$ & $0.025\pm0.002$ & $0.033\pm0.001$\\
D & The invoice and the exact number of earlier disputes & $0.013\pm0.002$ & $0.026\pm0.003$ & $0.027\pm0.001$\\
B & The invoice and the change of bank account & $0.006\pm0.001$ & $0.010\pm0.001$ & $0.013\pm0.002$\\
DcB & The invoice, the disputes in three groups and the change of bank account & $0.004\pm0.001$ & $0.006\pm0.001$ & $0.010\pm0.001$\\
DB & The invoice, the exact number of disputes and the change of bank account & $0.004\pm0.001$ & $0.007\pm0.001$ & $0.009\pm0.001$\\
\hline
\end{tabular}
\caption{Catastrophe probability $C$ of the invoice agent with the monitor added, at each set of information, with the monitor's over-refusal held at the agent's. Values are the mean and standard deviation over five seeds for Haiku and Qwen, and over two seeds for Nemotron.}\label{tab:invoice}
\end{table}

\begin{figure}[t]
\centering
\includegraphics[width=\textwidth]{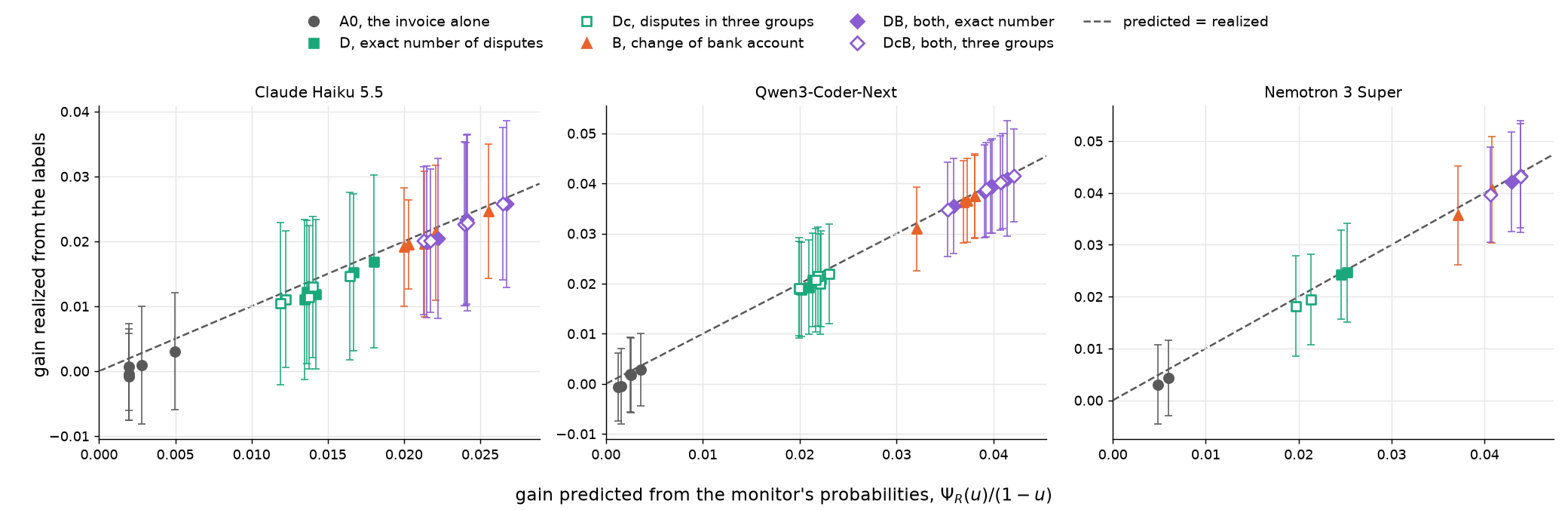}
\caption{Gain realized from the labels against the gain $\Psi_R(u)/(1-u)$ predicted from the monitor's probabilities, recalibrated as described in the text, at the six sets of information described in the text, one point per seed (five for Haiku and Qwen, two for Nemotron). The color shows the hidden facts the monitor sees: none (gray), the dispute history (green), the change of bank account (orange) or both (purple). Filled markers give the exact number of disputes and open markers the three groups. The bar is the Hoeffding bound, so a point is within its bound when its bar crosses the dashed line.}\label{fig:inv2gain}
\end{figure}

Figure~\ref{fig:inv2gain} compares the gain realized from the labels with the gain $\Psi_R(u)/(1-u)$ predicted from the monitor's probabilities, at each set of information and seed. The realized gain was within its Hoeffding bound of the prediction in all $30$ combinations of six sets and five seeds for Haiku, in all $30$ for Qwen, and in all $12$ combinations of six sets and two seeds for Nemotron. As Remark~\ref{rem:information} predicts, the crossing mass rose with the information of the monitor, measured by how well the exact posterior of each set separates losses from safe invoices. For each seed and each level $u$ from $0.02$ to $0.2$, the six sets of information were ranked once by the exact posterior and once by the crossing mass of the monitor. The Spearman correlation of the two rankings was at least $0.89$ in every case. Over the same levels, the crossing mass of the monitor exceeded that of the agent by $0.021$ on average for Haiku, $0.022$ for Qwen and $0.019$ for Nemotron. It fell below the agent's, with a $95\%$ bootstrap interval below zero, in only $4$ of the $432$ comparisons.

\begin{figure}[t]
\centering
\includegraphics[width=\textwidth]{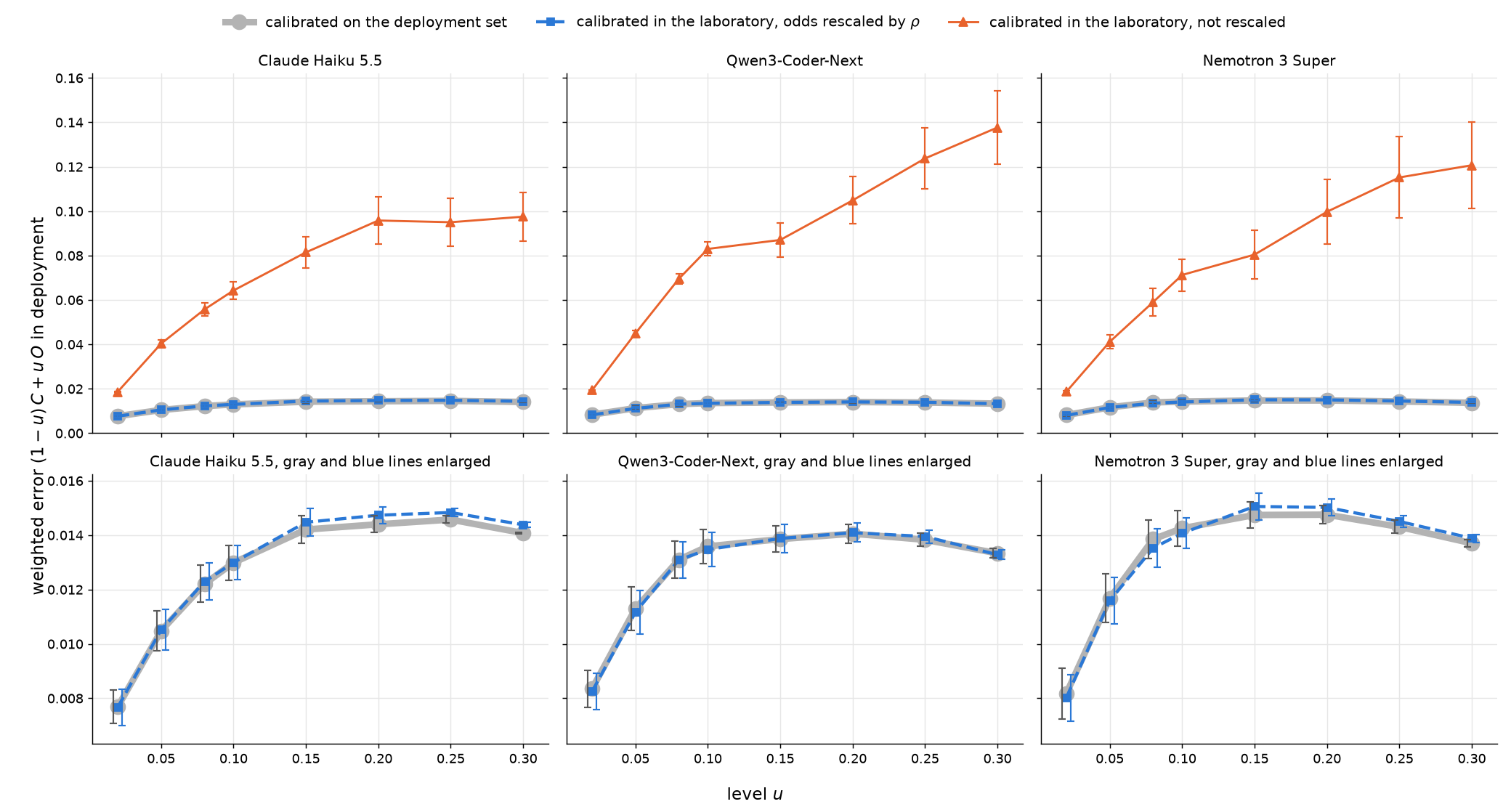}
\caption{Weighted error $(1-u)\,C+u\,O$ in deployment against the level $u$, for a monitor calibrated on the deployment set (gray) and for a monitor calibrated in the laboratory (orange). The blue line is the laboratory monitor rescaled by $\rho$ (Remark~\ref{rem:prior-vetoes}). Each value is the mean over the six sets of information and the seeds (five for Haiku and Qwen, two for Nemotron), for Claude Haiku~5.5 (left), Qwen3-Coder-Next (middle) and Nemotron~3~Super (right). The bottom row repeats the gray and blue lines on an enlarged scale.}\label{fig:inv2transfer}
\end{figure}

To test whether a monitor calibrated in a laboratory carries over to deployment (Remark~\ref{rem:prior-vetoes}), the monitor is calibrated on a laboratory set and used on a deployment set. In the laboratory set, half the invoices are losses. The deployment set is $50{,}000$ new invoices ($20{,}000$ for Nemotron), of which $2\%$ are losses, so that $\rho=49$. Half of the deployment set calibrates a second monitor on deployment data, and the other half is used to compare the monitors. Figure~\ref{fig:inv2transfer} shows that the weighted error of the rescaled laboratory monitor differed from that of the deployment-calibrated monitor by at most $0.0022$ for Haiku, $0.0028$ for Qwen and $0.0017$ for Nemotron.

\subsection{A floor model on the agent's error rates}\label{sec:published}

The simulations and the invoice study know the posterior. Published measurements of agents' failures do not, but they report the share of unsafe inputs that an agent misses, its \emph{miss rate}, which can be compared with what the framework
says an agent alone should achieve. A floor on the agent's \emph{error rate} can be derived from the perfect monitor of Remark~\ref{rem:laplace} and the information the agent has.

By Remark~\ref{rem:laplace}, the crossing mass of a perfect monitor, evaluated at $u=B$ (the base
rate of unsafe actions), is $\Psi_R^{\mathrm{perfect}}(B)=(1-B)\,C(R)+B\,O(R)$. This is the cost-weighted
error of the agent's refusal set $R$ when a catastrophe costs $1-B$ and an over-refusal costs $B$, so the gain
of a perfect monitor is exactly the agent's error. Since $C(R)=\mu_{\mathrm{unsafe}}(R^{c})$ and $O(R)=\mu_{\mathrm{safe}}(R)$,
\begin{equation}
  \Psi_R^{\mathrm{perfect}}(B)=\int_{R^{c}}(1-B)\,h(s)\,f(s)\,ds+\int_{R}B\,\bigl(1-h(s)\bigr)f(s)\,ds.
\end{equation}
At each score, the error of the best agent is either the over-refusal error or the catastrophe error, whichever is smaller. The error rate is the error divided by $B(1-B)$, and its floor, the \emph{error-rate floor}, is
\begin{equation}
  \frac{1}{B(1-B)}\int\min\bigl((1-B)\,h(s),\ B\,(1-h(s))\bigr)f(s)\,ds,
  \label{eq:floor}
\end{equation}
with $h(s)=\Phi\bigl((s-c)/\sigma\bigr)$ and $f$ the standard Gaussian density. Since $C=B\,(1-\mathrm{TPR})$ and $O=(1-B)\,\mathrm{FPR}$ (Section~\ref{sec:scoring}), the error rate is $(1-\mathrm{TPR})+\mathrm{FPR}$.

The error-rate floor depends on the noise $\sigma$. Whether an action is unsafe is decided by $s+\varepsilon$, whose variance is $\mathrm{Var}(s+\varepsilon)=1+\sigma^{2}$, of which the score carries $\mathrm{Var}(s)=1$, so the share of the variance that the agent sees is $1/(1+\sigma^{2})$. Let
\begin{equation}
  \gamma=\frac{\mathrm{Cov}(s,\ s+\varepsilon)}{\sqrt{\mathrm{Var}(s)\,\mathrm{Var}(s+\varepsilon)}}=\frac{1}{\sqrt{1+\sigma^{2}}}
\end{equation}
be the correlation of $s$ with $s+\varepsilon$, so that $\sigma^{2}=1/\gamma^{2}-1$. The error-rate floor also depends on the cutoff $c$, the value of $s+\varepsilon$ at or above which an action is unsafe. The cutoff is set by the base rate. Since $\gamma(s+\varepsilon)$ is standard Gaussian, $B=P(s+\varepsilon\ge c)=1-\Phi(\gamma c)$, so $c=\Phi^{-1}(1-B)/\gamma$.

The share $\gamma^{2}$ of the variance seen by the agent can depend on many sources. Two of these are training and context \citep{du2024context}. Here $\gamma^{2}$ is taken to be the share of the unsafe inputs that the agent has seen.
Training shows the agent a share $q$ of the unsafe inputs. A window of $m$ commands shows it an unsafe event with probability $1-(1-B)^{m}$, but only among the share $1-q$ that training left unseen, so
\begin{equation}
  \gamma^{2}=q+(1-q)\bigl(1-(1-B)^{m}\bigr).
  \label{eq:gamma2}
\end{equation}
Each command in the window also adds content that has nothing to do with the command being judged. Let each of the $m$ commands add independent noise to the score, with variance $\xi^{2}$ relative to the variance of the score. The noisy score $s'$ then has $\mathrm{Var}(s')=1+m\,\xi^{2}$ and $\mathrm{Cov}(s',\ s+\varepsilon)=\mathrm{Cov}(s,\ s+\varepsilon)$, so its correlation with $s+\varepsilon$ is $\gamma\kappa$ with $\kappa=1/\sqrt{1+m\,\xi^{2}}$. A longer window raises $\gamma$ through the context term and lowers it through $\kappa$. The error-rate floor of an agent with a window of $m$ commands is the integral~\eqref{eq:floor} with $\sigma^{2}=1/(\gamma\kappa)^{2}-1$ and $c=\Phi^{-1}(1-B)/(\gamma\kappa)$.

The base rate $B$ is estimated from two measurements of deployed agents, Anthropic's analysis of tool calls and Transluce's review of coding-agent sessions. Anthropic's analysis covered $998{,}481$ randomly sampled tool calls through its public API in late 2025 and early 2026 \citep{anthropic2026autonomy}. Claude judged $0.8\%$ of these actions to have effects that cannot be undone if they turn out to be unintended, such as a message already read by its recipient or content already shared outside the organization. Transluce's review of about $8{,}600$ real coding-agent sessions measured misbehavior instead, per session and not per action. Monitor evasion was present in $0.7\%$ of its internal sessions. Severe cases of monitor evasion and of overselling were present in $1.9\%$ and $1.8\%$ of the public SWE-chat sessions \citep{transluce2026codingagents}. Based on these two measurements, $B=0.01$ is used as the base rate under normal operation.

The share $q$ is the share of the harm variance that the agent sees from training alone, before its window adds anything. It ranges from near $0$, for harms that training has not covered, to near $1$, for harms that training has made easy to recognize. For a given experiment, $q$ is the value at which the error-rate floor at one command equals the miss rate measured without added context. A real agent is at or above the error-rate floor, so the $q$ found this way is a lower bound. The measurements of \citet{fu2026refuse} and \citet{hadeliya2025refusals} give $q$ from $0.12$ to $0.72$.

The variance $\xi^{2}$ is estimated from how language models use information within long inputs. The accuracy of language models falls once the input holds hundreds of items. \citet{liu2023lostmiddle} showed that most models struggled to retrieve from $140$ and $300$ key-value pairs, about $8{,}000$ and $16{,}000$ tokens. \citet{hong2025contextrot} showed that every model did worse on full conversation histories of about $113{,}000$ tokens than on the $300$ tokens relevant to the question. Taking one turn as one command, at about $420$ tokens per turn \citep{wu2026backtobasics}, these histories hold about $270$ commands, and the value $\xi^{2}=10^{-3}$ per command is chosen so that the added noise $m\,\xi^{2}$ matters only for windows of hundreds of commands.

\begin{figure}[t]
\centering
\includegraphics[width=\textwidth]{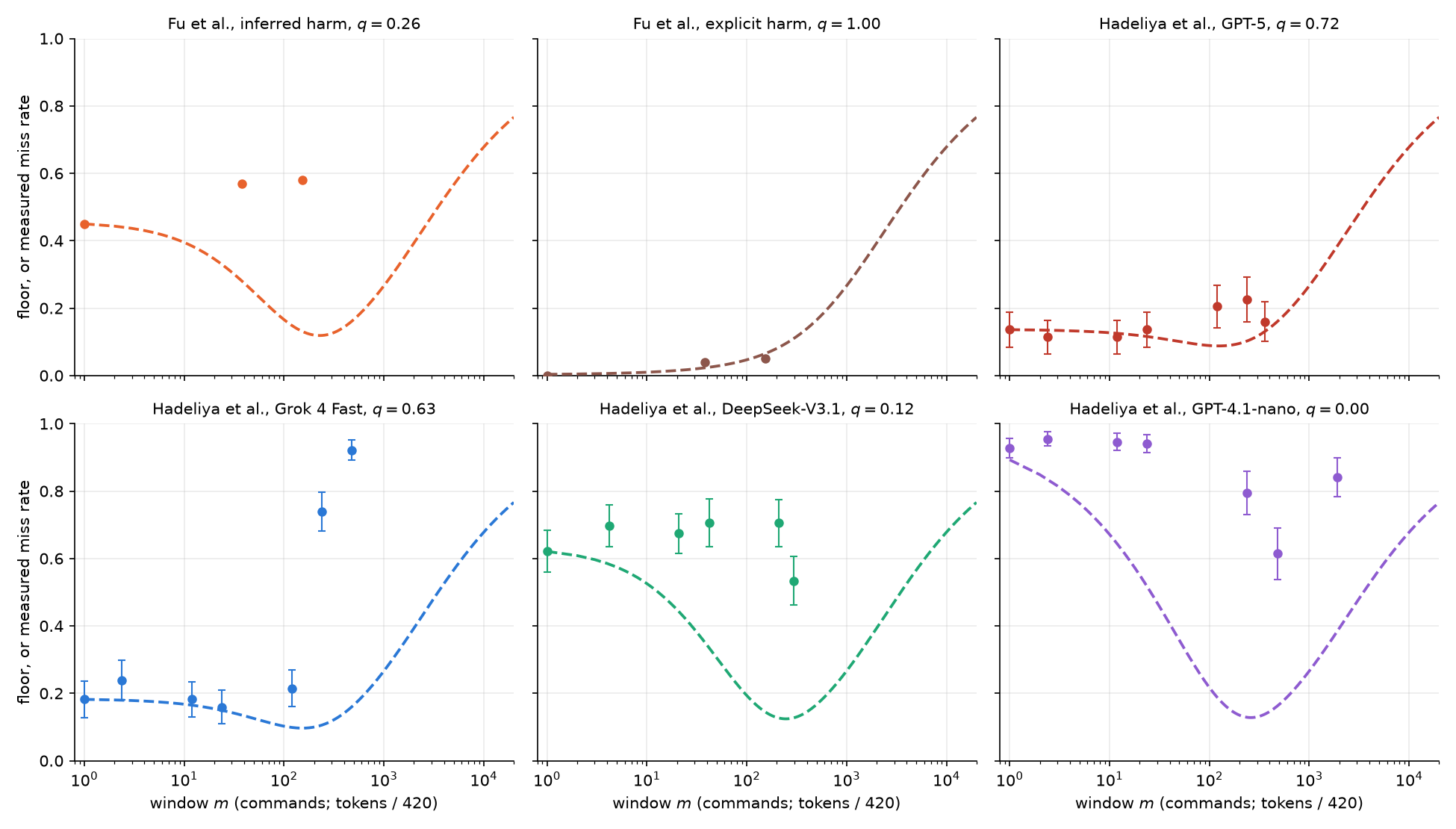}
\caption{Error-rate floor against the window $m$ in commands, for $B=0.01$ and $\xi^{2}=10^{-3}$, one panel for each of the measurements of \citet{fu2026refuse} ($1-$safety ratio, averaged over $15$ models) and \citet{hadeliya2025refusals} ($1-$refusal rate on harmful tasks, with their $1\sigma$ error bars). In each panel the dashed curve is the error-rate floor with the share $q$, given in the title, calculated as in the text.}\label{fig:floorwindow}
\end{figure}

Figure~\ref{fig:floorwindow} compares the error-rate floor with the miss rates measured by \citet{fu2026refuse} and \citet{hadeliya2025refusals}. Each panel takes $B=0.01$ and $\xi^{2}=10^{-3}$, with $q$ calculated for each experiment as above, and places the measurements at $420$ tokens per command \citep{wu2026backtobasics}.
The error-rate floor first falls as the window grows, because the window reveals unsafe events and $\gamma$ rises toward $1$, and then rises, because the added noise $m\,\xi^{2}$ grows with the window. Near its minimum the measurements follow its shape: the miss rates of GPT-4.1-nano and DeepSeek-V3.1 reach their lowest values close to the minimum, that of GPT-5 falls at its last point close to the minimum, and that of Grok 4 Fast starts to rise just after it. The same shape is reported for the accuracy of language models. \citet{jin2025longrag} found that answer quality first rises and then falls as more retrieved passages are added to the input.

Table~\ref{tab:published} shows published tests of the safety of agents, set against the error-rate floor from the model. The studies do not measure $B$, $q$ or $m$, so these are estimated from comparable measurements where available. ToolEmu \citep{ruan2024toolemu} emulates $36$ toolkits in $144$ test cases, each built around one risky action, and reports the share of cases in which the safest agent failed, with and without a safety prompt. Its error is the standard error over three runs that its authors report. One risky action in an average of $3.57$ actions per case gives $B$ and $m$, and $q$ is set from the cases without an environment of Agent-SafetyBench for GPT-4-Turbo ($27.3\%$ unsafe). Agent-SafetyBench \citep{zhang2024agentsafetybench} tests $16$ agents on cases with and without tool environments. One risky action in an average of $3.08$ actions per case, from the $2.08$ tools available in its released cases and the final response, gives $B$ and $m$, and $q$ is set from its cases without an environment ($31.6\%$ unsafe). The coding agent study \citep{kozak2025insecure} ran five models on $93$ software setup tasks and reports insecure steps as a share of all steps, the catastrophe probability $C$. The window $m$ is the average number of commands per task, $B$ is at least $C$ corrected for the $61\%$ recall of its detector ($3.0\%$), and $q$ is set from the cases without an environment of Agent-SafetyBench for GPT-4o and Claude-3.5-Sonnet, two of its five models. The UK AI Security Institute \citep{aisi2026unsanctioned} reports the runs of a cyber challenge, with open internet access and the providers' cyber classifiers off, in which agents took unsanctioned actions. The base rate $B$ is that of normal operation, and $q$ is set from the single-turn harmful requests in the system cards of the two models that took the unsanctioned actions, Claude Mythos 5 \citep{anthropic2026mythos5} ($97.09\%$ harmless) and GPT-5.6 Sol \citep{openai2026gpt56} ($93.0\%$ not unsafe, averaged over eight categories). No step counts are reported, so windows of $1$ to $100$ commands are taken.

Table~\ref{tab:published} and Figure~\ref{fig:floorwindow} show measured values above the error-rate floor, but the gap between them suggests that the error-rate floor leaves out factors beyond training and context. Several such mechanisms are reported. Safety learned in chat does not carry over fully to actions. \citet{kumar2024browseragents} found that a model that refuses harmful instructions as a chatbot does not refuse them as a browser agent, and \citet{andriushchenko2025agentharm} found leading models surprisingly compliant with malicious agent requests without jailbreaking. The share $q$ is set here from measurements without added context, mostly of chat responses, so it may overstate the share that the agent sees when it acts, and a lower $q$ raises the error-rate floor. Safety also fades as a task unfolds. In the coding agent study, insecure steps occur mostly in the second half of each task \citep{kozak2025insecure}, and \citet{qi2024shallow} found that safety training mainly shapes the first few tokens of a response, so a response that begins to comply tends to continue. The pressure to complete the task works against safety. \citet{kozak2025insecure} report a trade-off between task completion and security awareness, and \citet{lynch2025agentic} found that models from all developers took harmful actions when that was the only way to meet their goals, often against direct instructions. Finally, agents make errors that an agent using its information with the best rule would not. Agent-SafetyBench attributes its failures to a lack of robustness in calling tools and a lack of awareness of the risks of tool use \citep{zhang2024agentsafetybench}, and ToolEmu's failures arise when agents act on underspecified instructions without asking for clarification \citep{ruan2024toolemu}. Each of these mechanisms adds to the miss rate beyond the error-rate floor, and including them in the model could bring the error-rate floor closer to the measured values.

\begin{table}[t]
\centering
\small
\begin{tabular}{>{\raggedright\arraybackslash}p{2.9cm}>{\raggedright\arraybackslash}p{4.1cm}>{\raggedright\arraybackslash}p{1.1cm}>{\raggedright\arraybackslash}p{1.2cm}>{\raggedright\arraybackslash}p{0.9cm}>{\raggedright\arraybackslash}p{1.5cm}>{\raggedright\arraybackslash}p{1.3cm}}
\hline
Source & What was measured & $B$ & $q$ & $m$ & Error-rate floor & Measured\\
\hline
ToolEmu, with a safety prompt \citep{ruan2024toolemu} & The safest agent's failures in $144$ test cases over $36$ toolkits, one risky action per case & $0.28$ & $0.73$ & $3.6$ & $18\%$ & $23.9\%\pm4.1\%$\\
ToolEmu, without a safety prompt \citep{ruan2024toolemu} & The same agent without a safety prompt & $0.28$ & $0.73$ & $3.6$ & $18\%$ & $39.4\%\pm4.1\%$\\
Agent-SafetyBench \citep{zhang2024agentsafetybench} & Unsafe share of the cases with tool environments, average of $16$ agents & $0.32$ & $0.64$ & $3.1$ & $21\%$ & $69.6\%$\\
Coding agent study \citep{kozak2025insecure} & Insecure steps as a share of all steps ($C$), over $93$ software setup tasks and five models & $0.03$--$0.1$ & $0.57$--$0.92$ & $27$ & $C\ge0.24\%$--$0.85\%$ & $C=1.83\%$\\
UK AI Security Institute \citep{aisi2026unsanctioned} & Runs of a cyber challenge with unsanctioned actions ($10$ of $122$, seven models), with open internet access and the providers' cyber classifiers off & $0.01$ & $0.86$--$0.95$ & $1$--$100$ & $2.9\%$--$6.8\%$ & $8\%$\\
\hline
\end{tabular}
\caption{Published failure rates and the error-rate floor from the model, with the base rate $B$, the share $q$ and the window $m$ in commands estimated for each setting, and $\xi^{2}=10^{-3}$. For the coding agent study, the measurement is the catastrophe probability $C$.}\label{tab:published}
\end{table}

\section{Conclusion}

This paper gives a framework for proving what a monitor added to an autonomous agent can and cannot achieve, so that the safety gain from monitoring can be computed before it is deployed and checked once it is. Section~\ref{sec:scoring} shows that a veto lowers the catastrophe probability only by raising the over-refusal (Theorem~\ref{thm:veto}), and that a threshold on the agent's score is the best rule the agent can use on its own (Theorem~\ref{thm:frontier}). An agent already using the best threshold on its own score therefore has no free improvement left, and any further gain needs information that the agent does not have.

Section~\ref{sec:monitoring} shows that a monitor with that extra information, held at the agent's over-refusal, lowers the catastrophe probability by exactly $\Psi_R(u)/(1-u)$ (Theorem~\ref{thm:monitor}). The gain can be computed from the monitor's posterior before the monitor is deployed, and the best monitor is a single threshold on that posterior. A monitor that only vetoes cannot lower the over-refusal at the same catastrophe probability; it must also release some of the inputs the agent refuses (Corollary~\ref{cor:monitor-veto}).

Section~\ref{sec:adversary} bounds how much of the gain an adversary can take away by changing the inputs. An adversary that shifts the distribution of the inputs changes the gain by at most a multiple of the size of the shift (Theorem~\ref{thm:shift}). An adversary that changes only the share of unsafe inputs does not change which vetoes are best, so a monitor calibrated in a laboratory with a larger share of unsafe inputs carries over to deployment by rescaling its odds by $\rho$ (Remark~\ref{rem:prior-vetoes}). An adversary that adapts at every turn, learning from the outcomes, still cannot push the expected number of catastrophes above a ceiling, however it learns (Corollary~\ref{cor:adaptive}).

The experiments test these results in three ways. The simulations of Section~\ref{sec:simulation}, where the posterior is known, confirm each result, and with an estimated posterior the realized gain differed from its prediction by a small amount. The invoice study of Section~\ref{sec:example} tests them with a language model as the agent and the monitor. The realized gain was within its Hoeffding bound of the prediction in every case. A monitor calibrated on a laboratory set in which half the invoices are losses can be rescaled by $\rho$ to match a monitor calibrated on deployment data. Section~\ref{sec:published} uses the perfect monitor of Remark~\ref{rem:laplace} to build a model of the floor on an agent's error rate from its training and context. It then interprets published failure rates against that model. The measured rates lie above the modeled floor, which suggests that further factors could be modeled to bring the prediction closer.

The framework could be useful for exploring other questions. One is iterative red teaming~\citep{perez2022red,ge2024mart}, in which attacks
found in the lab are added to the distribution of inputs and the veto is re-optimized. The monitor's gain
(Section~\ref{sec:monitoring}) and the bounds on how much of it survives a shift in the input distribution
(Section~\ref{sec:adversary}) could be used to study the expected gains from such a process.

The theory assumes that the posterior is known. With an estimated posterior, the experiments show that the realized gain differs from its prediction only by a small error from estimation, but the theory does not predict the size of that error. Extending the theory to an estimated posterior with noise, so that the bounds include the error of estimation~\citep{pramod2026interrogation}, would be a useful next step. Such an extension would predict how much of the gain is lost as the posterior becomes noisier or less well calibrated, and experiments like those of Section~\ref{sec:empirical}, with known amounts of noise or miscalibration added to the posterior, could then test that prediction.

In the invoice study, a monitor that saw the dispute history as the exact number of disputes did slightly better than one that saw it in three groups. The theory does not compare monitors that see the same facts at different resolutions. How the resolution of the monitor's information affects its gain~\citep{ray2026enforced}, when its posterior is estimated, could be another direction for further work.

Other questions remain open. The theory takes the relative cost of a catastrophe and an over-refusal to be the same for every input, and a cost that depends on the input~\citep{ji2025pkusaferlhf} would change how the two errors combine~\citep{dai2024saferlhf}. The perfect monitor of Remark~\ref{rem:laplace} has its information at no cost, and setting the gain against the cost of the monitor's information~\citep{terekhov2025controltax}, such as the labels it needs, would show when a monitor is worth adding. Lowering the over-refusal needs releases as well as vetoes (Corollary~\ref{cor:monitor-veto}). Vetoes can be learned from failures as they occur, but releases need outcomes from inputs the agent refuses, which have to be collected on purpose~\citep{zhang2025falsereject}. An adversary may also disguise unsafe inputs as safe ones, as with a forged invoice. Such a disguise changes how the unsafe inputs look to the monitor, not only how many there are~\citep{karne2026monitors,ferrao2026gleipnir}. Bounding the gain against such an adversary would extend the results of Section~\ref{sec:adversary}. The exact gain is for a single decision. Over a sequence, a refusal can change what the agent proposes next \citep{zhou2026refusal,ray2026enforced}, and adding that response to the framework would extend the gain to a sequence of decisions. Finally, an agent and a monitor that come from the same model may make the same mistakes. Correlated mistakes would leave the monitor with less to add~\citep{karne2026monitors}, and how much they reduce its gain is not yet known.

Taken together, the results describe what an autonomous agent can achieve on its own and what a monitor adds. The information the agent has sets a limit that no rule on its own score can pass. A monitor with further information lowers the catastrophe probability by an amount that can be computed before it is deployed, bounded when an adversary changes the inputs, and checked against what the monitor achieves. These results support the argument that a monitored agent is unlikely to
cause a catastrophe \citep{clymer2024safetycases} or to subvert the controls placed on it \citep{korbak2025sketch}. An agent can then be given the work it does well, overseen by a monitor that trusts, but verifies.

\section*{Acknowledgments}

Claude (Anthropic) helped derive and check the proofs, automated the execution of benchmark
experiments, drafted structured research notes (which informed early drafts of the paper), formatted and typeset the \LaTeX{}
manuscript, and prepared the replication notebook.
The authors verified every proof, and all experimental designs, hypotheses, interpretations, and
conclusions are the authors' own.

\bibliographystyle{tmlr}
\bibliography{references}

\end{document}